\documentclass[10pt,twocolumn,letterpaper]{article}

 \usepackage[pagenumbers]{cvpr}      %
\usepackage{amsfonts,bm,makecell,algorithm,algpseudocode}
\usepackage{bbm}
\definecolor{cvprblue}{rgb}{0.21,0.49,0.74}
\usepackage[pagebackref,breaklinks,colorlinks,allcolors=cvprblue]{hyperref}

\def\confName{CVPR}
\def\confYear{2027}

\title{Compact and Unified Feed-Forward 4D Gaussian Splatting}

\author{
Minseo Lee$^{1*}$ \quad
Joonhyuk Park$^{1*}$ \quad
Byeonghyeon Lee$^{1}$ \quad
Minhyeok Roh$^{1}$ \\[2pt]
Bongho Lee$^{2}$ \quad
Joonsoo Kim$^{2}$ \quad
Eunbyung Park$^{1\dagger}$ \\[6pt]
{\normalsize $^{1}$Yonsei University} \\
{\normalsize $^{2}$Electronics and Telecommunications Research Institute (ETRI)} \\
{\normalsize \url{https://minshirley.github.io/Compact-FF4DGS/}}
}
\begin{document}

\twocolumn[{%
\renewcommand\twocolumn[1][]{#1}%
\maketitle
\begin{center}
    \centering
    \captionsetup{type=figure}
    \includegraphics[width=\textwidth]{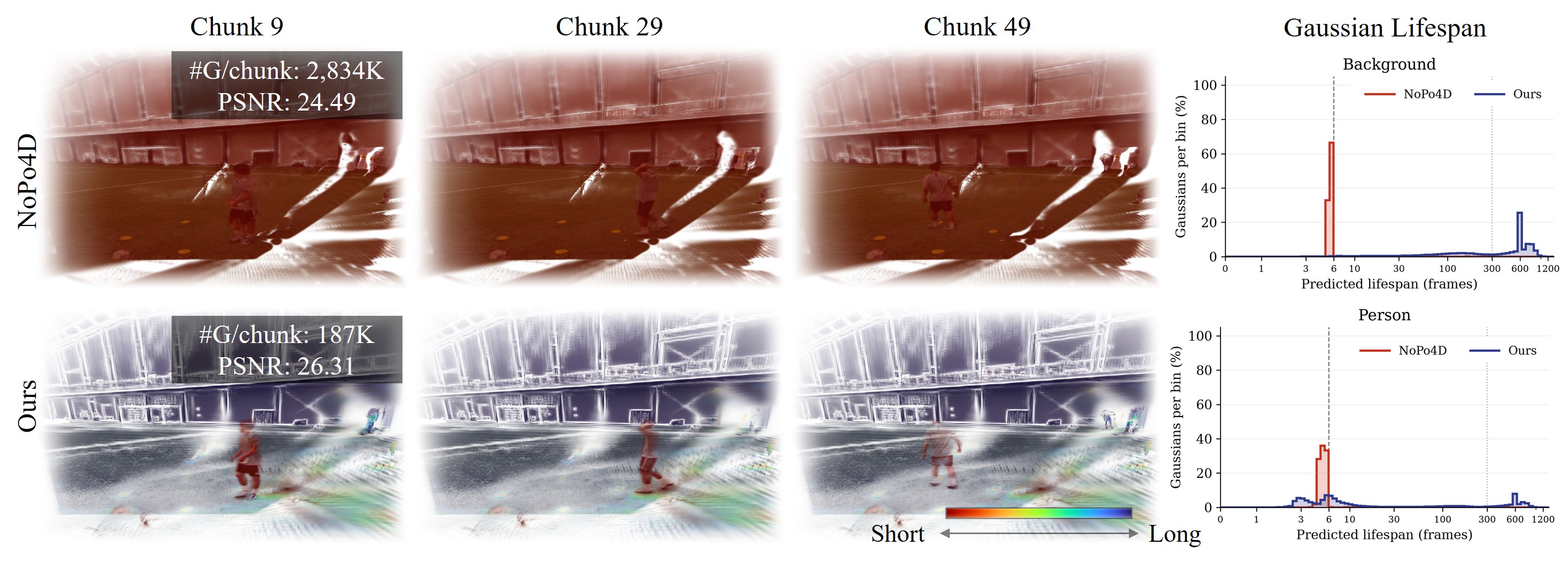}
    \captionof{figure}{\textbf{Predicted Gaussian lifespans on a long multi-view sequence.} Left: Gaussians at chunks 9, 29, and 49, colored by predicted lifespan. NoPo4D reconstructs each chunk independently, as most Gaussians live only within their source chunk. With selection-aware autoregressive training, background Gaussians persist and are reused across chunks, while dynamic content is refreshed more often. Right: lifespan distributions for background, and person Gaussians.}
    \label{fig:teaser}
\end{center}%
}]

\begingroup
\renewcommand{\thefootnote}{\fnsymbol{footnote}}
\footnotetext[1]{Equal contribution.}
\footnotetext[2]{Corresponding author.}
\endgroup

\begin{abstract}
4D Gaussian Splatting (4DGS) enables high-fidelity reconstruction and real-time rendering of dynamic scenes. Despite advances in feed-forward methods that avoid costly per-scene optimization, producing compact, spatiotemporally consistent representations of long multi-view sequences remains challenging. We present a pose-free, feed-forward framework that reconstructs a unified, compact 4D Gaussian representation from unposed videos captured by static, synchronized cameras. First, we introduce an autoregressive reconstruction scheme that combines efficient chunk-wise processing with reference and previous-chunk memories maintained in a key--value (KV) cache. These memories promote spatial and temporal consistency without the computational overhead of global attention across the entire sequence. Second, inspired by the predict-and-correct principle of video compression, we reuse previously reconstructed Gaussians and allocate new ones only where reconstruction errors indicate they are needed, reducing redundancy within and across chunks. Applying this strategy during autoregressive training encourages Gaussians to persist across chunks. Our method achieves higher PSNR than NoPo4D with 93--95\% fewer Gaussians on N3DV and ExoRecon and reduces chunk-boundary jitter on N3DV.
\end{abstract}
\section{Introduction}
\label{sec:intro}

4D Gaussian Splatting (4DGS)~\cite{yang2024deformable,wu20244d,duan20244d,yang2024real,wang2025freetimegs} has emerged as a promising approach for high-fidelity reconstruction and real-time rendering of dynamic scenes. Its ability to synthesize novel viewpoints of time-varying content has motivated applications and emerging industrial adoption in sports broadcasting~\cite{huang2025echoes,yang2025imvid}, immersive entertainment~\cite{yang2025imvid}, and virtual production~\cite{xu2025virtually}. However, conventional 4DGS methods rely on per-scene optimization, iteratively fitting Gaussian representations to each captured multi-view video sequence. The resulting reconstruction latency and computational cost limit their use in applications that require interactive rapid turnaround or real-time reconstruction.

Feed-forward methods~\cite{xu20254dgt,kim2026learning,yang2026neoverse,lin2026movies,wu2026streamsplat} enable rapid reconstruction by directly predicting 4D Gaussians from input images. In a field largely focused on monocular video, NoPo4D~\cite{balice2026no} is particularly suited to multi-camera capture because it can exploit complementary geometric and appearance cues across views without requiring known camera poses. However, NoPo4D reconstructs temporal chunks independently, which can produce inconsistent camera poses and misaligned geometry across chunks. Moreover, its dense pixel-aligned predictions repeatedly represent the same scene content both within and across chunks. These issues are closely related because a shared coordinate frame is needed to reliably reuse Gaussians across chunks. This motivates our feed-forward reconstruction framework, which aligns temporal chunks and reuses Gaussians to construct a unified and compact 4D scene representation while preserving reconstruction fidelity.

First, we propose an autoregressive feed-forward 4DGS reconstruction framework that combines the computational efficiency of chunk-wise processing with cross-chunk consistency. Applying global attention across all input frames becomes prohibitively expensive for long sequences, motivating the temporal chunking strategy adopted by prior work. Rather than reconstructing chunks independently, we propagate context through a key–value (KV) cache that maintains two complementary forms of memory. \emph{Reference memory} preserves context from reference chunk, providing a persistent spatial information that guides subsequent reconstruction in the coordinate frame established by that chunk. \emph{Previous memory} carries context from the immediately preceding chunk to promote temporal continuity between adjacent chunks. Together, these memories support spatially aligned, temporally coherent reconstruction with a limited attention context, making it computationally efficient and allowing 4D Gaussians from different chunks to be accumulated into a unified scene representation.

Second, we introduce a feed-forward 4DGS generation strategy that produces compact 4DGS representations while maintaining high reconstruction fidelity. Compactness is critical for practical deployment, as the size of the Gaussian representation directly affects storage requirements, GPU memory usage, and rendering efficiency.
Our approach draws inspiration from video compression, where conventional codecs, such as H.264/AVC~\cite{H264AVC} and HEVC~\cite{HEVC}, exploit temporal redundancy through motion-compensated prediction and residual coding.
Following this predict-and-correct principle, we reuse previously reconstructed Gaussians rather than repeatedly generating redundant Gaussians for the same scene content, allocating new Gaussians only where reconstruction errors indicate that the existing representation is insufficient.

To this end, we perform error-guided Gaussian allocation at both intra- and inter-chunk levels. Within each chunk, reconstruction errors guide the selection of a compact subset of Gaussians across timestamps. Across chunks, we reuse previously reconstructed Gaussians and allocate additional ones only where the accumulated representation cannot adequately explain the current observations. Crucially, autoregressive reconstruction and error-guided selection are mutually reinforcing: shared coordinates and cached context from autoregressive modeling enable cross-chunk Gaussian reuse, while incorporating both selection stages into autoregressive training suppresses redundant generation and allows observations from later chunks to supervise earlier Gaussians. This compels retained Gaussians to extend their lifespans where they continue to contribute, reducing temporal redundancy while preserving reconstruction fidelity.

Our contributions are as follows:
\begin{itemize}
    \item We introduce an autoregressive feed-forward framework for unposed multi-view videos that enables cross-chunk Gaussian reuse through shared camera parameters and a bounded key–value cache.
    \item We integrate error-guided Gaussian selection into autoregressive training, encouraging temporal reuse and producing a compact accumulated representation.
    \item On N3DV and ExoRecon, our method uses 95.2\% and 93\% fewer Gaussians than NoPo4D while achieving 0.53 dB and 1.82 dB higher PSNR, at a modest cost in SSIM and LPIPS on N3DV.
\end{itemize}

\section{Related Work}

\subsection{Feed-Forward 3D Reconstruction}
Feed-forward geometry models predict geometric quantities and correspondences directly from images, providing priors for 3D reconstruction~\cite{wang2024dust3r,leroy2024grounding,wang2025vggt,lin2025depth,wang2026vggtomega}.
In feed-forward Gaussian reconstruction, posed methods use known camera geometry and cross-view feature aggregation to predict Gaussian representations~\cite{charatan2024pixelsplat,chen2024mvsplat,kang2026multi}.
Pose-free methods reconstruct Gaussians from unposed images through canonical-space prediction, supervision from pretrained geometry models, or separate geometry and appearance networks~\cite{ye2025no,jiang2025anysplat,jeong20262xplat}.

\subsection{Optimization-Based 4D Reconstruction}
Optimization-based 4D Gaussian methods model scene dynamics through time-conditioned deformation of canonical Gaussians~\cite{luiten2024dynamic,yang2024deformable,wu20244d,lu20243d} or explicit spatio-temporal primitives~\cite{duan20244d,yang2024real,wang2025freetimegs,liao2026sharptimegs,yeom2026trigs,wang2026retimegs}.
Monocular approaches also use structured motion representations, such as $\mathrm{SE}(3)$ motion bases in Shape of Motion~\cite{wang2025shape} and motion scaffolds in MoSca~\cite{lei2025mosca}.   
These methods fit a scene representation separately for each input sequence, incurring optimization cost for each new scene.

\subsection{Feed-Forward 4D Reconstruction}
Feed-forward methods reconstruct dynamic scenes from monocular videos without scene-specific optimization~\cite{xu20254dgt,yang2026neoverse,liang2024feed,lin2026movies,wu2026streamsplat,kim2026learning}.
Other methods predict dynamic Gaussians from posed image sets~\cite{ma20264d} or unposed image pairs~\cite{hur2026ufo}.
In the unposed multi-view setting, DGGT~\cite{chen2026dggt} targets dynamic driving scenes, and NoPo4D~\cite{balice2026no} aggregates features across views and timestamps.
However, DGGT's per-frame Gaussian maps can introduce redundancy across frames, and NoPo4D's evaluation on short temporal chunks leaves long-sequence consistency an open question.
We follow NoPo4D's unposed multi-view setting and construct a single compact 4D Gaussian representation that remains consistent across views and throughout a long video sequence.
\section{Method}
\label{sec:method}

\subsection{Preliminaries}
\label{sec:Preliminary}

Our framework builds upon NoPo4D~\cite{balice2026no}, a pose-free feed-forward method that reconstructs dynamic Gaussians from unposed multi-view videos. NoPo4D encodes multi-view frames with a pretrained Depth Anything 3~\cite{lin2025depth} (DA3) backbone, whose depth and camera heads predict per-frame depth and camera parameters. From the shared DA3 features, a Gaussian head predicts per-pixel Gaussians, and each Gaussian ($g$) consists of position ($\mu_g$), scale ($s_g$), rotation ($q_g$), color ($c_g$), and opacity ($\alpha_g$) at its source timestamp ($\tau_g$), while a motion encoder aggregates cross-view and cross-frame features to predict forward and backward linear and angular velocities (${l}_g^{\pm},{\omega}_g^{\pm}$), together with a temporal covariance ($\sigma_g$) that controls its lifespan. NoPo4D~\cite{balice2026no} processes a long sequence as short temporal chunks and reconstructs a set of 4D Gaussians $\mathcal{G}_k$ independently for each chunk $k$. Each Gaussian $g \in \mathcal{G}_k$ is parameterized as,
\begin{equation}
g = \bigl(
\underbrace{\mu_g, s_g, q_g, c_g, \alpha_g}_{\text{3D attributes}},
\;\underbrace{\tau_g, \sigma_g, l_g^{\pm}, \omega_g^{\pm}}_{\text{temporal attributes}}
\bigr).
\end{equation}

\begin{figure*}[!t]
    \centering
    \includegraphics[width=\textwidth]{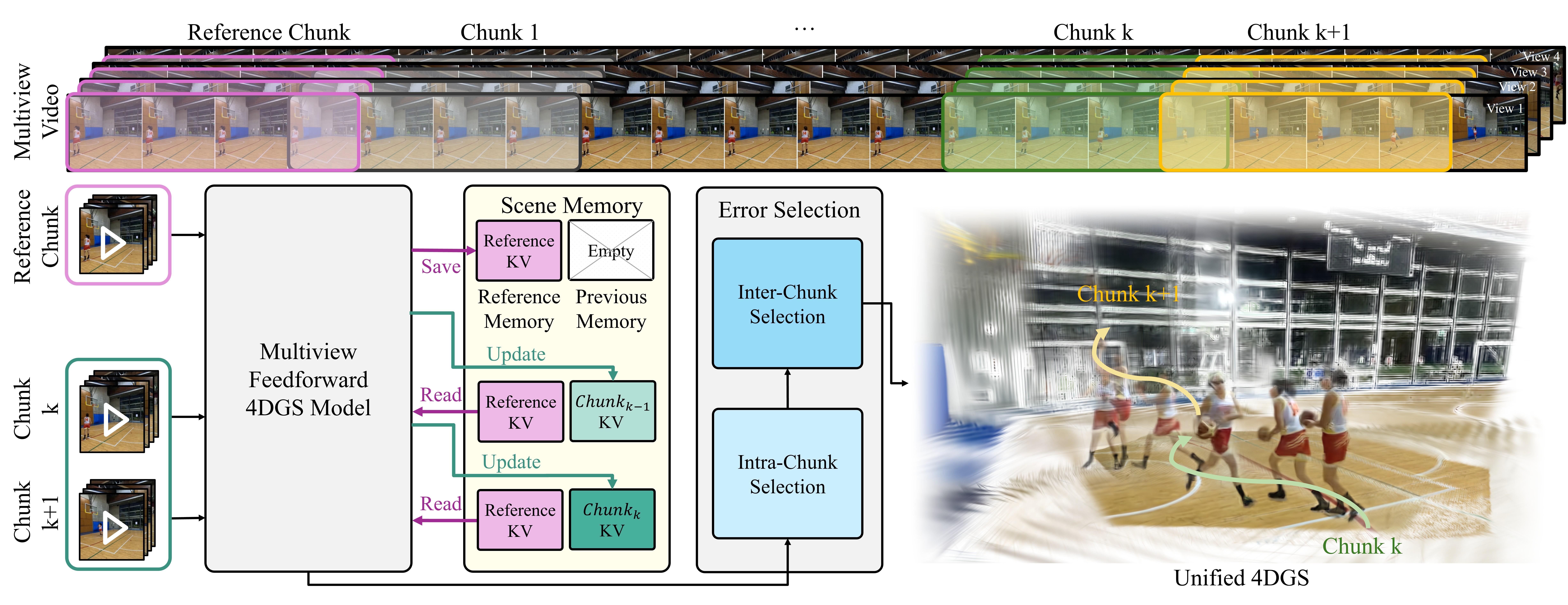}
    \caption{\textbf{Overview of our framework.} We reconstruct temporal chunks autoregressively and reduce redundancy through error-guided Gaussian selection within and across chunks.}
    \label{fig:framework}
\end{figure*}

\subsection{Framework Overview}
\label{sec:overview}

Given synchronized, unposed multi-view videos, our proposed feed-forward framework reconstructs a unified and compact 4D Gaussian representation (Fig.~\ref{fig:framework}).
To keep computation tractable for long sequences, we process the sequence as temporal chunks and predict pixel-aligned 4D Gaussians within each chunk using separate geometry, appearance, and motion branches (\cref{sec:per_chunk}).
Autoregressive Cross-Chunk Reconstruction (\cref{sec:ar_reconstruction}) uses shared camera parameters and cached context from earlier chunks to maintain consistency across the sequence.
Error-Guided Gaussian Selection (\cref{sec:selection}) uses reconstruction errors to identify which Gaussians to retain within and across chunks.
We also propose an autoregressive training scheme (\cref{sec:training}), where later observations supervise Gaussians selected in earlier chunks, encouraging their reuse across chunks.

\subsection{Per-Chunk Gaussian Prediction}
\label{sec:per_chunk}

\noindent\textbf{Chunk Inputs and Gaussians.}
Each chunk $k$ contains the frames captured by all cameras at $N$ timestamps $t_{k,1} < \dots < t_{k,N}$, and adjacent chunks share one boundary timestamp, \ie, $t_{k,N} = t_{k+1,1}$. For each timestamp $t_{k,i}$ and camera pose $v$, we generate one Gaussian per sampled pixel. We denote by $v_g, p_g, \tau_g$ the camera pose, pixel, and timestamp from which Gaussian $g$ originates, respectively, where $\tau_g = t_{k,i}$. We denote by $\mathcal{G}_{k,i}$ the Gaussians generated at timestamp $t_{k,i}$ across all input views, and by $\mathcal{G}_k = \bigcup_i \mathcal{G}_{k,i}$ all Gaussians in chunk $k$.

\noindent\textbf{Decoupled Geometry and Appearance Branches.}
Unlike NoPo4D~\cite{balice2026no}, which predicts all static attributes with a single Gaussian head on the shared geometry features, we decouple geometry and appearance into separate branches. The geometry branch, built on DA3~\cite{lin2025depth}, determines Gaussian centers ${\mu}_g$ by unprojecting its predicted depth with the predicted camera parameters. The appearance branch, %
independently predicts the color SH coefficients ${c}_g$, scale ${s}_g$, rotation ${q}_g$, and scalar opacity $\alpha_g$. To avoid predicting redundant per-pixel Gaussians at full resolution, the appearance branch predicts one Gaussian per $2 \times 2$ pixel patch.

\noindent\textbf{Bidirectional Motion and Temporal Visibility.}
Our motion branch, initialized from the motion encoder of NoPo4D~\cite{balice2026no}, predicts forward and backward linear and angular velocities $(l_g^{\pm}, \omega_g^{\pm})$ to update each Gaussian's position and orientation over time.
To model asymmetric visibility, we use separate temporal radii $r_g^-$ and $r_g^+$ before and after the source timestamp $\tau_g$, respectively.
Let $\alpha_g$ denote the opacity at $\tau_g$. For $t \ne \tau_g$, the opacity decays as
\begin{equation}
\alpha_g(t) = \alpha_g \exp\!\left(-\frac{(t-\tau_g)^2}{2(\kappa r_g^\pm)^2}\right),
\end{equation}
where $r_g^\pm$ is $r_g^-$ for $t<\tau_g$ and $r_g^+$ for $t>\tau_g$, and $\kappa$ is a fixed scaling constant.
We detail the choice of $\kappa$ in the supplementary material.

\subsection{Autoregressive Cross-Chunk Reconstruction}
\label{sec:ar_reconstruction}

\noindent\textbf{Cached Cross-Chunk Attention.}
With fixed cameras, we reuse the camera parameters predicted from the first chunk for depth unprojection and rendering across all chunks in a common coordinate frame. We process chunks sequentially and let each chunk access context from preceding chunks through layer-specific key--value (KV) caches. The caches are applied to the global attention layers of the geometry and appearance branches, which aggregate information across views and timestamps (\cref{sec:impl}). 

We maintain two memories: a reference memory, which stores the keys and values of the reference chunk to provide persistent scene context, and a previous memory, which stores those of the immediately preceding chunk to maintain temporal continuity.
Let $\mathcal{I}_k$ denote a set of chunk indices at step $k$, with $\mathcal{I}_1= \{1\}$, $\mathcal{I}_2= \{1,2\}$, and $\mathcal{I}_k= \{1,k-1,k\}$ for $k\geq 3$.
At each cached layer $\ell$, we compute
\begin{equation}
H_k^\ell = \operatorname{Attn}\!\left(
Q_k^\ell,\,[K_j^\ell]_{j\in\mathcal{I}_k},\,[V_j^\ell]_{j\in\mathcal{I}_k}
\right),
\label{eq:cached_attention}
\end{equation}
where $Q_k^\ell$, $K_k^\ell$, and $V_k^\ell$ are the queries, keys, and values of chunk $k$ at layer $\ell$, $H_k^\ell$ is the resulting attention output for the tokens of chunk $k$, and $[\cdot]_{j\in\mathcal{I}_k}$ denotes concatenation in the order given by $\mathcal{I}_k$. After processing the reference chunk, its keys and values are stored as the reference memory, which remains fixed throughout the sequence. After processing each non-reference chunk, its keys and values replace the previous memory. Each layer thus maintains a fixed number of memory slots, one for the reference chunk and one for the most recent chunk, so the memory does not grow with sequence length.

\begin{figure*}[t!]
    \centering
    \includegraphics[width=\textwidth]{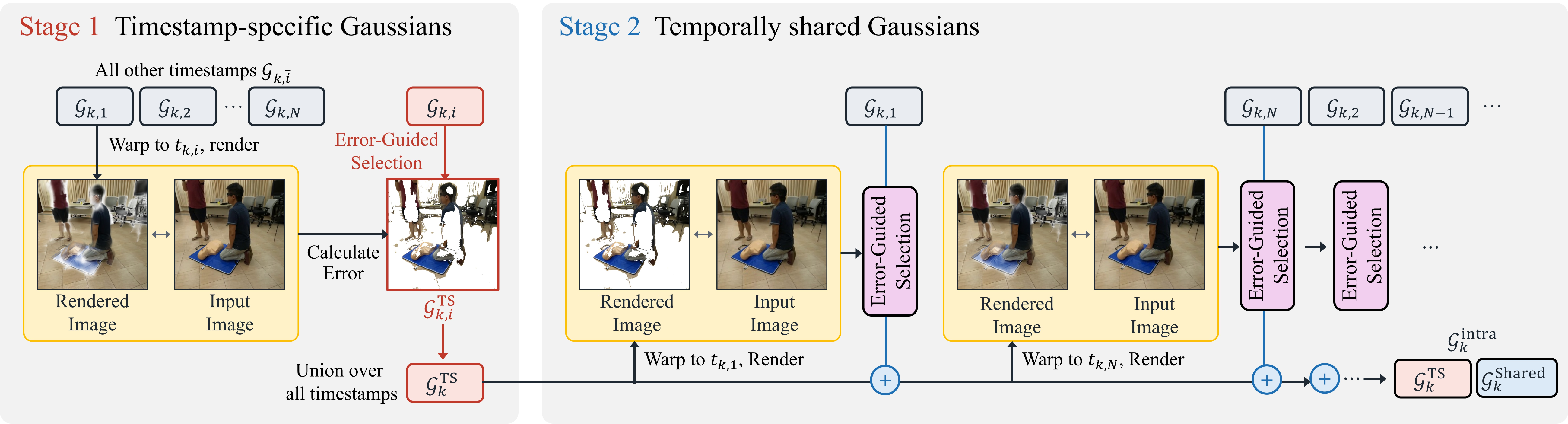}
    \caption{\textbf{Intra-chunk Gaussian selection.}
    \emph{Stage 1:} For each timestamp $t_{k,i}$, the Gaussians from all other timestamps are warped to $t_{k,i}$ and rendered. The Gaussians from the timestamp $t_{k,i}$ whose source pixels remain underrepresented are retained as timestamp-specific Gaussians $\mathcal{G}_{k,i}^{\mathrm{TS}}$, and their union over all timestamps forms $\mathcal{G}_k^{\mathrm{TS}}$.
    \emph{Stage 2:} Starting from $\mathcal{G}_k^{\mathrm{TS}}$, Gaussians at underrepresented pixels are added as temporally shared Gaussians $\mathcal{G}_k^{\mathrm{shared}}$, and the final Gaussian selection in each chunk $k$ is $\mathcal{G}_k^{\mathrm{intra}} = \mathcal{G}_k^{\mathrm{TS}} \cup \mathcal{G}_k^{\mathrm{shared}}$.}

    \label{fig:intra_selection}
\end{figure*}

\subsection{Error-Guided Gaussian Selection}
\label{sec:selection}

In video coding~\cite{H264AVC,HEVC}, temporal redundancy is reduced by predicting frames from reference frames and encoding only the residuals.
Following this principle, we use reconstruction errors to identify regions that need additional Gaussians.
Since the autoregressive reconstruction in \cref{sec:ar_reconstruction} places all Gaussians in a shared coordinate frame, Gaussians from different timestamps and chunks can be compared and reused.
Redundancy arises from repeated predictions of the same scene content, both across timestamps withing a chunk and across different chunks.

To assess which regions a Gaussian set $\mathcal{S}$ already represents, we warp its Gaussians to the target time $t$ using their predicted motion and render them from view $v$.
We mark a pixel $p$ as underrepresented ($u(p;\mathcal{S},t,v)=1$) if its RGB error, inverse-depth error, or local DSSIM~\cite{ssim} exceeds the corresponding threshold, and set $u$ to $0$ otherwise (see the supplementary material for the error definitions).
We apply this criterion in both intra-chunk and inter-chunk selection.

\subsubsection{Intra-Chunk Gaussian Selection}
\label{sec:intra_chunk_selection}

Within chunk $k$, the Gaussians $\mathcal{G}_k = \bigcup_i \mathcal{G}_{k,i}$ generated at timestamps $t_{k,1},\dots,t_{k,N}$ (\cref{sec:per_chunk}) often redundantly represent the same scene content. As illustrated in \cref{fig:intra_selection}, we select a subset $\mathcal{G}_k^{\mathrm{intra}} \subseteq \mathcal{G}_k$ in two stages. Stage~1 identifies content specific to each timestamp, and Stage~2 identifies Gaussians shared across timestamps.

\noindent\textbf{Stage 1: Timestamp-specific Gaussians.}
For each target timestamp $t_{k,i}$, we first aggregate the Gaussians from all timestamps within the chunk except $t_{k,i}$ itself, denoted by $\mathcal{G}_{k,\bar{i}}$, and then we warp them to timestamp $t_{k,i}$.
Here, warping moves each Gaussian from its source timestamp to $t_{k,i}$ using its predicted linear and angular velocities and applies its temporal opacity.
After warping the Gaussians to $t_{k,i}$, we render them and compare the rendered result with the input images at the timestamp $t_{k,i}$ to find poorly reconstructed regions.
These regions may correspond to newly visible content or to areas where the predicted motion does not adequately express the observations.
We retain the Gaussians from $\mathcal{G}_{k,i}$ only if their corresponding pixels are underrepresented. More formally, we construct the timestamp-specific Gaussians as follows:
\begin{equation}
\mathcal{G}_{k,i}^{\mathrm{TS}} = \bigl\{\, g \in \mathcal{G}_{k,i} \;\big|\; u(p_g;\ \mathcal{G}_{k,\bar{i}},\ \tau_g,\ v_g) = 1 \,\bigr\}.
\end{equation}
Repeating this for all $N$ timestamps yields the timestamp-specific Gaussians $\mathcal{G}_k^{\mathrm{TS}} = \bigcup_i \mathcal{G}_{k,i}^{\mathrm{TS}}$.

\noindent\textbf{Stage 2: Temporally shared Gaussians.}
If Gaussians from two timestamps each reconstruct the same region, the Stage~1 may discard both, leaving the region uncovered.
Stage~2 recovers such regions incrementally, starting from $\mathcal{S}_k^{(0)} = \mathcal{G}_k^{\mathrm{TS}}$.
We visit the timestamps in the order $\pi = (1, N, 2, N{-}1, \dots)$, alternating between the earliest and latest unvisited ones to exploit bidirectional motion.
At the $n$-th visit, with $i = \pi_n$, we warp the current set to $t_{k,i}$, render it, and add the Gaussians from $\mathcal{G}_{k,i}$ whose source pixels remain underrepresented:
\begin{equation}
\mathcal{S}_k^{(n)} = \mathcal{S}_k^{(n-1)} \cup \bigl\{\, g \in \mathcal{G}_{k,i} \;\big|\; u(p_g;\ \mathcal{S}_k^{(n-1)},\ \tau_g,\ v_g) = 1 \,\bigr\}.
\end{equation}
After all $N$ visits, the final intra-chunk selection is $\mathcal{G}_k^{\mathrm{intra}} = \mathcal{S}_k^{(N)}$, which contains the timestamp-specific Gaussians $\mathcal{G}_k^{\mathrm{TS}}$ and the temporally shared Gaussians $\mathcal{G}_k^{\mathrm{shared}}$ added in the Stage~2.

\begin{figure}[t]
    \centering
    \includegraphics[width=\columnwidth]{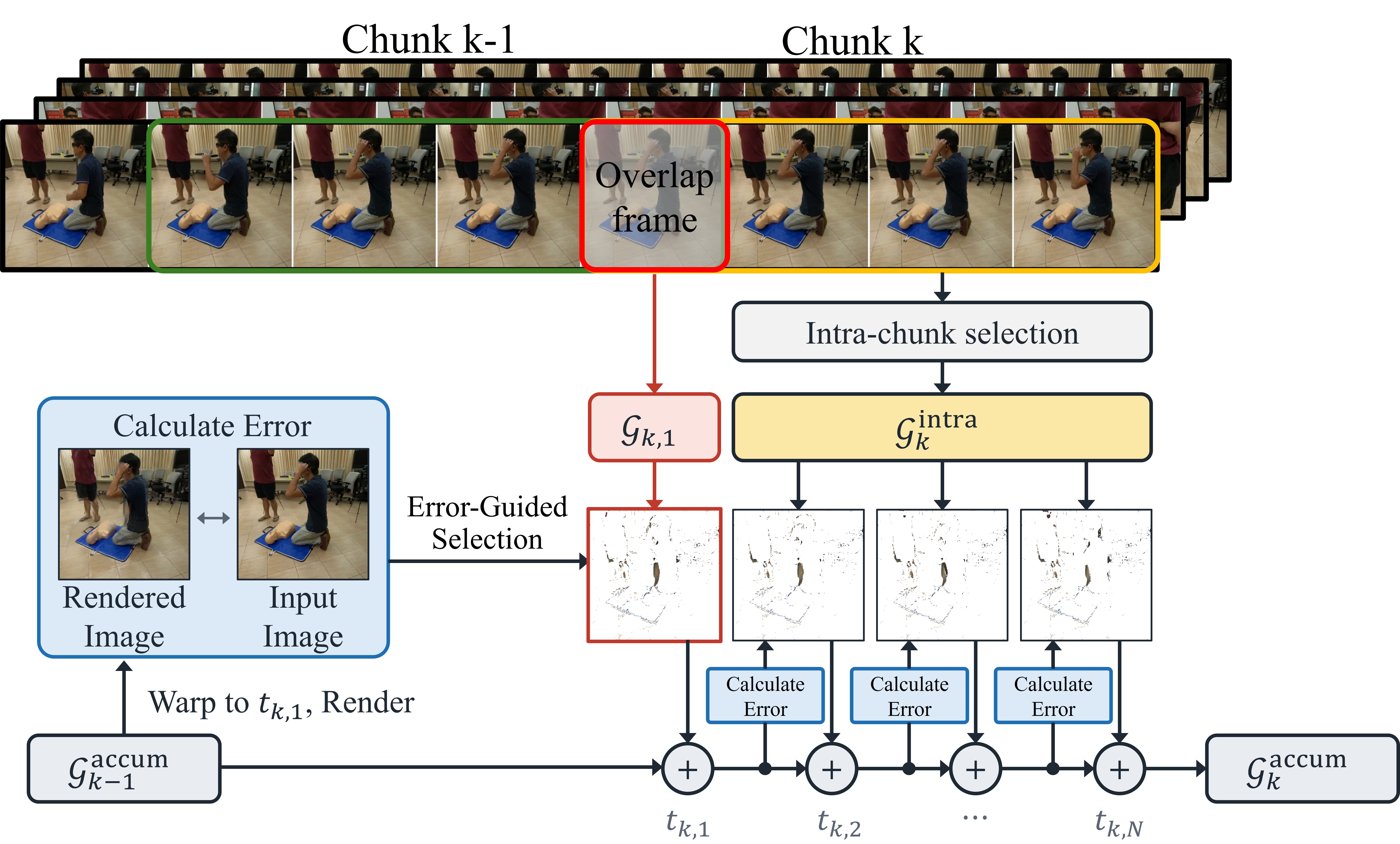}
    \caption{\textbf{Inter-chunk Gaussian selection.} After intra-chunk selection of chunk $k$, the accumulated Gaussians $\mathcal{G}^{\mathrm{accum}}_{k-1}$ from all preceding chunks are warped to each timestamp $t_{k,i}$ of chunk $k$ and rendered in order. Gaussians of chunk $k$ at pixels underrepresented by the accumulated set are added, so that later timestamps are evaluated with the updated set.}
    \label{fig:inter_selection}
\end{figure}

\subsubsection{Inter-Chunk Gaussian Selection}
\label{sec:inter_chunk_selection}

Intra-chunk selection reduces redundancy among timestamps within a chunk, but scene content recurring across chunks can still be represented repeatedly.
Since the proposed autoregressive framework places Gaussians from all chunks in a common coordinate frame, Gaussians from earlier chunks can be reused in later ones.
As illustrated in \cref{fig:inter_selection}, we maintain accumulated Gaussians $\mathcal{G}^{\mathrm{accum}}$ selected from preceding chunks and extend error-guided selection across chunks.

We initialize the accumulated set with the intra-chunk selection of the first chunk, $\mathcal{G}^{\mathrm{accum}}_1 = \mathcal{G}_1^{\mathrm{intra}}$.
For each subsequent chunk $k$, we first obtain $\mathcal{G}_k^{\mathrm{intra}}$ by intra-chunk selection.
Starting from $\mathcal{G}^{\mathrm{accum}}_{k,0} = \mathcal{G}^{\mathrm{accum}}_{k-1}$, we then visit the timestamps $t_{k,1}, \dots, t_{k,N}$ in order. At each $t_{k,i}$, we warp the current accumulated set to $t_{k,i}$, render it, and compare the rendering with the input images at the timestamp $t_{k,i}$ to find underrepresented pixels.
We then add those Gaussians as follows:
\begin{equation}
\mathcal{G}^{\mathrm{accum}}_{k,i} = \mathcal{G}^{\mathrm{accum}}_{k,i-1} \cup \bigl\{\, g \in \mathcal{C}_{k,i} \;\big|\; u(p_g;\ \mathcal{G}^{\mathrm{accum}}_{k,i-1},\ \tau_g,\ v_g) = 1 \,\bigr\},
\end{equation}
where $\mathcal{C}_{k,i} = \mathcal{G}_{k,1}$ for $i=1$ and $\mathcal{C}_{k,i} = \mathcal{G}_k^{\mathrm{intra}} \cap \mathcal{G}_{k,i}$ for $i \geq 2$.
The first timestamp $t_{k,1}$ is the boundary shared with chunk $k{-}1$. Intra-chunk selection judges its Gaussians only against other timestamps of chunk $k$ and may discard content that the preceding chunks do not cover. We therefore use all Gaussians at this timestamp before intra-chunk selection and evaluate them against the accumulated Gaussians from preceding chunks.
Since the accumulated set is updated at every visit, Gaussians added at earlier timestamps are also used when rendering at later timestamps.
After all timestamps are visited, we obtain $\mathcal{G}^{\mathrm{accum}}_k = \mathcal{G}^{\mathrm{accum}}_{k,N}$, which serves as the starting point for the next chunk.
Gaussians selected in earlier chunks thus represent recurring content, and each chunk adds only what the accumulated set cannot reconstruct.

\subsection{Training}
\label{sec:training}
\noindent\textbf{Selection-Aware Autoregressive Training.}
While error-guided selection can be applied at inference time, integrating it directly into autoregressive training is essential for learning long-term temporal persistence. Filtering redundant Gaussians during training removes the overcapacity of dense predictions and compels earlier Gaussians to extend their lifespans ($r_g^\pm$) across chunks under future supervision.
During training, each training sample consists of a reference chunk followed by several consecutive chunks. Unlike inference, the reference chunk is sampled from earlier in the sequence rather than fixed to the first chunk.
Each chunk has context frames for predicting Gaussians and held-out target frames for supervision.
We apply the selection described in \cref{sec:selection} during training and render each target view of chunk $k$ from the accumulated Gaussians $\mathcal{G}^{\mathrm{accum}}_k$.
Since $\mathcal{G}^{\mathrm{accum}}_k$ includes Gaussians selected in earlier chunks, the loss on later chunks also supervises them.
This encourages Gaussians to remain valid beyond their source chunks, and the gradients reach the appearance features of earlier chunks through the cross-chunk KV caches.

\noindent\textbf{Losses.}
For a rendered image $\hat{I}_t^v = \mathcal{R}(\mathcal{S}, t, v)$ and its ground truth $I_t^v$, the photometric loss $\mathcal{L}_{\mathrm{photo}}(\mathcal{S})$ combines MSE, LPIPS~\cite{zhang2018unreasonable}, and SSIM~\cite{ssim}.
The rendered images using only the accumulated Gaussians $\mathcal{G}^{\mathrm{accum}}_k$ provide no signal to the Gaussians excluded by selection.
We therefore also render each target view from $\mathcal{G}^{\mathrm{full}}_k$, all Gaussians predicted up to chunk $k$ before selection:
\begin{equation}
\mathcal{L}_{\mathrm{render}}
= \mathcal{L}_{\mathrm{photo}}(\mathcal{G}^{\mathrm{accum}}_k)
+ \lambda_{\mathrm{full}}\, \mathcal{L}_{\mathrm{photo}}(\mathcal{G}^{\mathrm{full}}_k).
\label{eq:dual_render_loss}
\end{equation}
Since selected Gaussians can be rendered at timestamps far from their source, errors in their motion and temporal radii grow over time.
We therefore supervise motion with optical flow~\cite{balice2026no,wang2024sea}, constrain static regions, apply a velocity sparsity prior, and keep the temporal radii within a prescribed range.
We also encourage near-binary opacities for the selected Gaussians.
Let $\mathcal{J}=\{\mathrm{flow},\mathrm{stat},\mathrm{vel},\mathrm{life},\mathrm{opa}\}$ index the auxiliary losses. The total objective is
\begin{equation}
\mathcal{L}
= \mathcal{L}_{\mathrm{render}}
+ \sum_{j\in\mathcal{J}} \lambda_j \mathcal{L}_j,
\label{eq:total_loss}
\end{equation}
where the exact forms of the regularizers and further details are provided in the supplementary material.

\begin{table*}[!t]
    \centering
    \footnotesize
    \caption{Quantitative comparison on N3DV and ExoRecon. A check mark indicates that camera poses are provided as input. \# Gaussians denotes the average number of Gaussians per chunk.}
    \label{tab:main_quantitative}
    \setlength{\tabcolsep}{4pt}
    \renewcommand{\arraystretch}{0.9}
    \resizebox{0.90\textwidth}{!}{%
        \begin{tabular}{@{}lcc*{2}{cccc}@{}}
            \toprule
            & & & \multicolumn{4}{c}{N3DV (Novel Time \& Novel View)}
                & \multicolumn{4}{c}{ExoRecon (Novel Time)} \\
            \cmidrule(lr){4-7}
            \cmidrule(lr){8-11}
            Method & Views & Input Poses
            & PSNR$\uparrow$ & SSIM$\uparrow$ & LPIPS$\downarrow$ & \# Gaussians$\downarrow$
            & PSNR$\uparrow$ & SSIM$\uparrow$ & LPIPS$\downarrow$ & \# Gaussians$\downarrow$ \\
            \midrule
            4DGT~\cite{xu20254dgt}          & Mono  & $\checkmark$ &  9.68 & 0.248 & 0.623 &   54K &  9.34 & 0.235 & 0.554 &   54K \\
            DGGT~\cite{chen2026dggt}        & Mono  & $\times$     & 16.72 & 0.501 & 0.373 &  803K & 13.55 & 0.369 & 0.532 &  803K \\
            NeoVerse~\cite{yang2026neoverse} & Mono  & $\times$     & 18.76 & 0.512 & 0.321 &  803K & 18.22 & 0.533 & 0.314 &  803K \\
            NoPo4D~\cite{balice2026no}      & Multi & $\times$     & 21.76 & 0.703 & 0.156 & 2983K & 24.49 & 0.858 & 0.105 & 2756K \\
            \midrule
            \textbf{Ours}                  & Multi & $\times$     & 22.29 & 0.693 & 0.180 &  142K & 26.31 & 0.846 & 0.107 &  187K \\
            \bottomrule
        \end{tabular}%
    }
\end{table*}

\section{Experiments}
\label{sec:experiments}

\subsection{Implementation Details}
\label{sec:impl}

\noindent\textbf{Training Dataset.}
We train on Ego-Exo4D~\cite{grauman2024ego} with $4$ synchronized exocentric cameras, skipping the first $60$ frames of each take. Images use a $448\times448$ base resolution, with one aspect ratio (height/width in $[0.5, 1]$) sampled per batch. Each training sample consists of a reference chunk and $2$ or $3$ consecutive chunks starting at a random position later in the sequence. For each camera, $12$ context frames are divided among these chunks, with at least $2$ per chunk, and adjacent chunks share their boundary frame. Each chunk also has $2$ target
frames per camera, sampled between its first and last context frames. We render with a random background color during training.

\noindent\textbf{Training Details.}
We train the motion encoder and the appearance branch, and freeze the remaining components. We initialize the lifespan output so that each temporal radius is about $1.4$ times the interval between adjacent input timestamps. We use AdamW~\cite{loshchilov2017decoupled} ($\beta_1=0.9$, $\beta_2=0.95$, weight decay $0.05$) with a $500$-step linear warm-up and cosine decay to $10\%$ over $10$k steps. The learning rate is $2.5\times10^{-5}$ for the motion encoder and the appearance branch, and $5\times10^{-5}$ for the velocity head and the appearance output head. We clip gradients per module at $0.5$ and train with bf16 mixed precision on $4$ GPUs, using one training sample per GPU.

\noindent\textbf{Selection Details.} 
Prior to error-guided selection, we prune low-opacity Gaussians with $\alpha_g < 0.01$. We set $\epsilon_{\mathrm{rgb}} = 0.10$, $\epsilon_d = 0.10$, and $\epsilon_s = 0.20$, compute the local DSSIM~\cite{ssim} over a $7 \times 7$ window, and apply the depth criterion only where the accumulated opacity exceeds $\delta = 0.5$. We use the same thresholds during training and evaluation. During evaluation only, selection also adjusts the lifespans of Gaussians in regions with large reconstruction errors, as detailed in the supplementary material.

\subsection{Experimental Setup}
\label{sec:experimental_setup}

\noindent\textbf{Datasets.}
We evaluate on six N3DV~\cite{li2022neural} scenes and five ExoRecon~\cite{grauman2024ego}
scenes from the validation split used by NoPo4D~\cite{balice2026no}.
N3DV supports joint novel-view and novel-time evaluation.
For ExoRecon, novel-view evaluation is difficult under the available camera configuration, so we evaluate novel-time reconstruction at the input cameras.

\begin{figure*}[t]
    \centering
    \includegraphics[width=\textwidth]{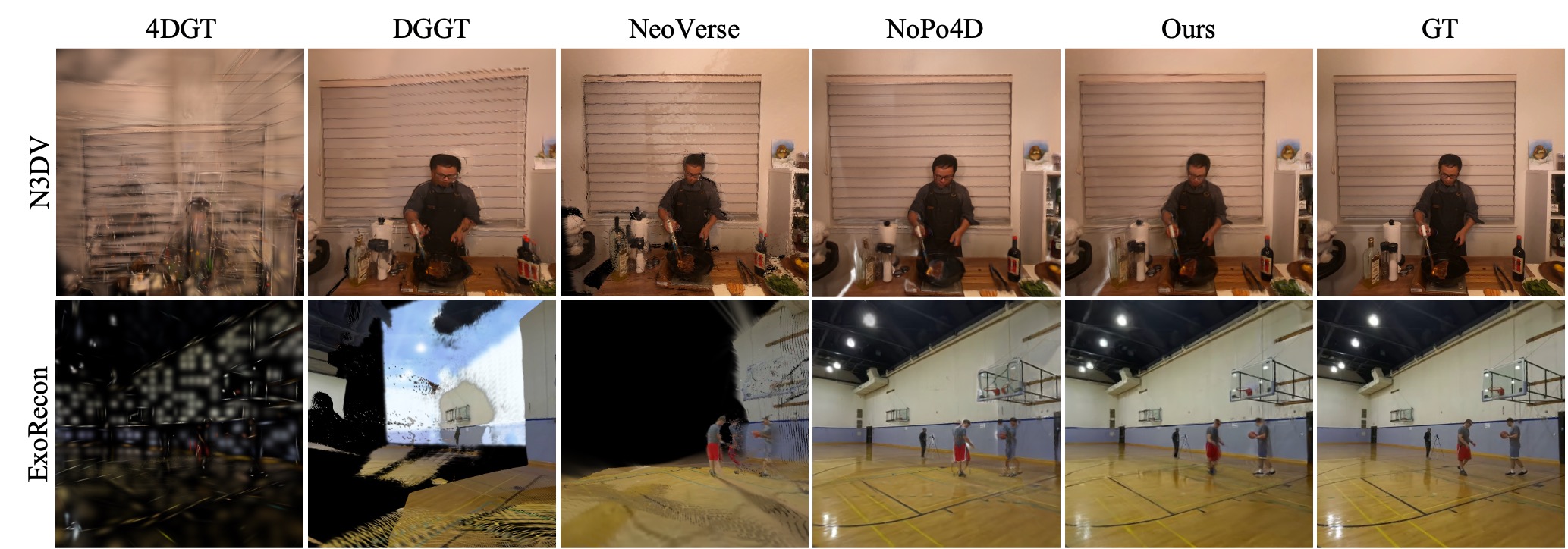}
    \caption{\textbf{Qualitative comparison on the N3DV and ExoRecon datasets.} We compare our method with 4DGT, DGGT, NeoVerse, and NoPo4D against the ground-truth images. Monocular baselines fail to recover consistent geometry, while NoPo4D exhibits blurring and ghosting around moving people. Our method reconstructs sharper human motion and cleaner background details with far fewer Gaussians.}
    \label{fig:mixed_quali}
\end{figure*}

\noindent\textbf{Baselines and inputs.}
We compare 4DGT~\cite{xu20254dgt}, DGGT~\cite{chen2026dggt}, NeoVerse~\cite{yang2026neoverse}, and NoPo4D~\cite{balice2026no}.
We use chunks spanning the same four timestamps and four camera viewpoints for all methods.
The monocular-sequence baselines receive one image at each timestamp, with the viewpoint changing over time, giving four input images per chunk.
The multi-view method, NoPo4D, receives all four cameras at each of the four timestamps, giving $4\times4=16$ input images per chunk.
Thus, the temporal extent is matched, while the number of input images reflects each method's input configuration.
4DGT receives calibrated input poses; the other three methods estimate poses from images. For a fair comparison with standard Gaussian representations, we train both NoPo4D and our model without view-dependent opacity spherical harmonics (opacity SH), 
following the NoPo4D training setup.
We provide an ablation comparing models with and without opacity SH in the supplementary material.

\noindent\textbf{Evaluation protocol.}
We evaluate $49$ chunks per scene at $448\times448$ resolution.
For a chunk starting at frame $s$, context timestamps are $s,s+2,s+4,s+6$, and evaluation timestamps are $s+1,s+3,s+5$.
On N3DV~\cite{li2022neural}, all three targets are rendered at held-out camera $00$. Predicted input camera poses are first aligned to the ground-truth calibration via $\mathrm{Sim}(3)$, and evaluation-time pose alignment (EPA) then refines only the target camera pose using the first target image, with Gaussians and intrinsics fixed. The same refined pose is used at all three target timestamps, and all three contribute to the reported metrics. On ExoRecon~\cite{grauman2024ego}, we evaluate all four cameras across all three target timestamps ($s+1$, $s+3$, and $s+5$) for the multi-view methods. For the monocular-sequence baselines, which only observe one viewpoint per timestamp, we evaluate camera $01$ at $s+1$, camera $02$ at $s+3$, and camera $03$ at $s+5$. All ExoRecon evaluations render directly from the predicted camera poses (or the calibrated input poses for 4DGT~\cite{xu20254dgt}) without $\mathrm{Sim}(3)$ alignment or EPA.

\noindent\textbf{Unified sequence evaluation.}
The baselines reconstruct and render each chunk independently, with camera poses established separately for each chunk.
Our method instead places all chunks in a shared coordinate system and combines them into a single Gaussian representation before rendering.
We establish the camera poses at the initial timestamp ($t=1$) and keep them fixed throughout the sequence, without re-estimating poses for subsequent chunks.
This evaluates spatial consistency across the entire sequence in addition to reconstruction quality within individual chunks.

\subsection{Comparison Experiments}
\label{sec:comparison}

\noindent\textbf{Results.}
As shown in Tab.~\ref{tab:main_quantitative}, our method achieves the highest
PSNR on N3DV and ExoRecon ($22.29$ and $26.31$\,dB), $0.53$ and $1.82$\,dB above
NoPo4D, reducing the Gaussians per chunk by $95.2\%$ and $93.2\%$
($2983$K$\to$$142$K and $2756$K$\to$$187$K). On N3DV, the stride-$2$ appearance
head accounts for a $3.7\times$ reduction ($803$K), and error-guided selection
removes a further $82.3\%$ (Tab.~\ref{tab:ab}). Our SSIM and LPIPS are close to
those of NoPo4D on ExoRecon but trail them on N3DV, reflecting the cost of
compaction: without selection, our model outperforms NoPo4D on all three metrics
($23.13$\,dB / $0.716$ / $0.153$; first row of Tab.~\ref{tab:ab}). Monocular
baselines lag far behind on both datasets, as single-view input per
timestamp poorly constrains dynamic scenes.

\begin{table}[t]
  \centering
  \small
  \setlength{\tabcolsep}{4pt}
    \caption{Temporal warping error ($\times 10^3$, $\downarrow$) averaged over six
    N3DV scenes. Moving regions ($\geq 1$\,px) are defined by reference flow
    magnitude. ``Boundary'' averages the 48 chunk transitions.}
  \label{tab:temporal-warp-breakdown}
  \begin{tabular}{lrrr}
    \toprule
    Method & All & Moving & Boundary \\
    \midrule
    GT (reference)    & 4.80 & 19.34 & 4.83 \\
    \midrule
    NoPo4D~\cite{balice2026no} (chunk)    & 7.42 & 27.84 & 20.96 \\
    NoPo4D~\cite{balice2026no} (unified)  & 8.17 & 26.33 &  7.01 \\
    Ours              & \textbf{3.10} & \textbf{25.61} & \textbf{3.91} \\
    \bottomrule
  \end{tabular}
\end{table}

\noindent\textbf{Temporal consistency.} 
Per-frame metrics do not directly measure frame-to-frame stability across chunk boundaries. We therefore measure the motion-compensated RGB warping error on the held-out \texttt{cam00} of all six N3DV scenes ($294$ adjacent frame pairs per scene). We warp each rendered frame to the next using SEA-RAFT~\cite{wang2024sea} flow estimated from ground-truth frames, and compute the mean L1 error over pixels that pass a forward--backward consistency check. We compare against NoPo4D under independent chunk-wise rendering (\emph{chunk}) and joint rendering after global $\mathrm{Sim}(3)$ alignment (\emph{unified}).

\subsection{Ablation Studies and Analysis}
\label{sec:Ablation}

\begin{figure}[t]
    \centering
    \includegraphics[width=\columnwidth]{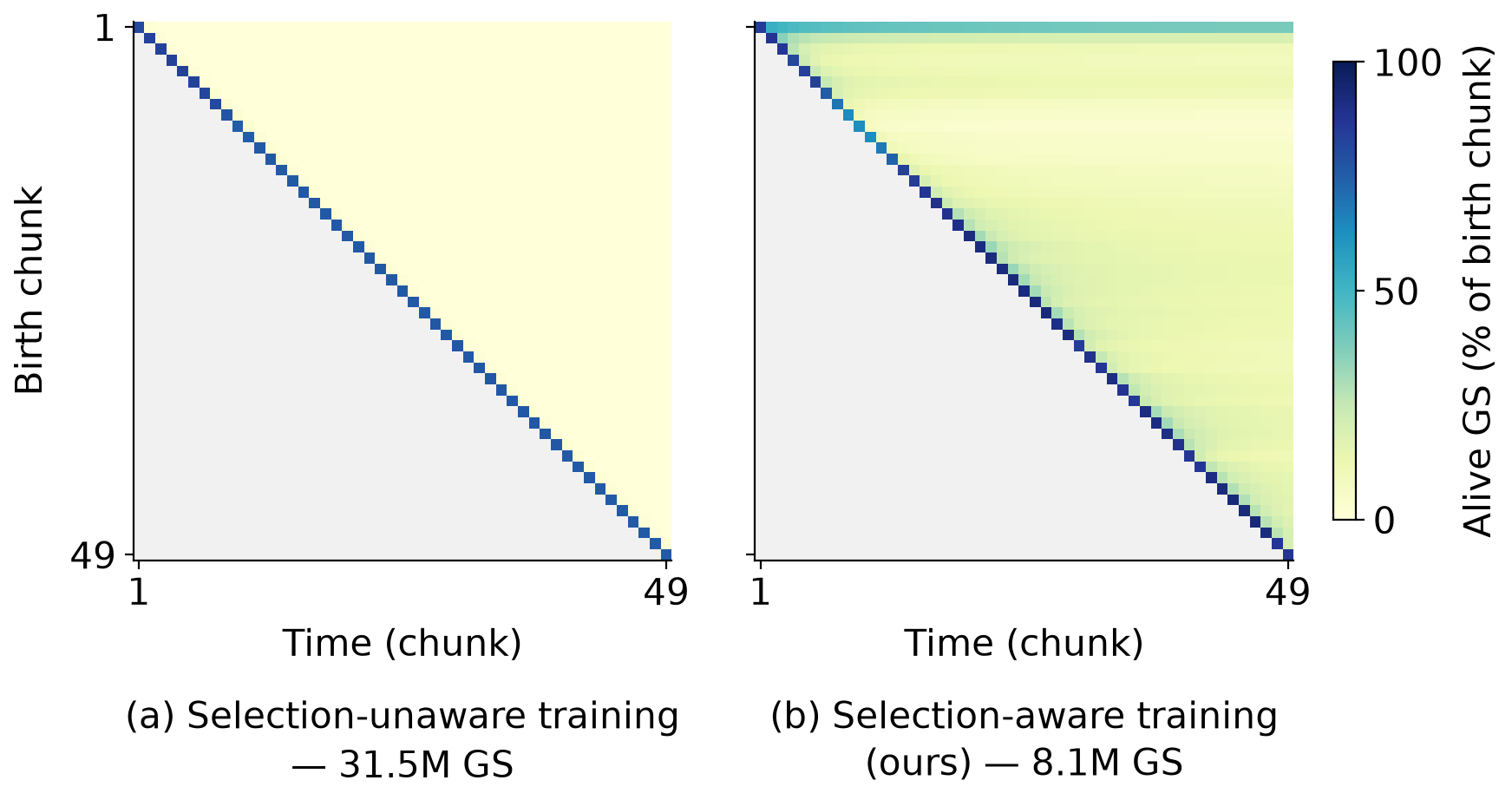}
    \caption{\textbf{Gaussian survival rate across chunks on ExoRecon.} Each cell $(i, j)$ shows the percentage of Gaussians initialized in chunk $i$ that remain active at chunk $j$. Without selection-aware training (a), predicted lifespans collapse immediately after the birth chunk (diagonal only), forcing every chunk to regenerate redundant Gaussians (31.5M total). With selection-aware training (b), the model learns meaningful temporal persistence—particularly retaining static background Gaussians from the reference chunk ($i = 1$) across the entire sequence—reducing total Gaussians by 74.3\% (to 8.1M).}
    \label{fig:lifespan_ablation}
\end{figure}

\begin{table}[t]
    \centering
    \footnotesize
    \caption{\textbf{Ablation study on Gaussian selection} on N3DV. We evaluate selection-aware training and test-time Gaussian selection.}
    \label{tab:ab}
    \setlength{\tabcolsep}{4pt}
    \renewcommand{\arraystretch}{1.05}
    \resizebox{\columnwidth}{!}{%
        \begin{tabular}{@{}cccccc@{}}
            \toprule
            Selection-Aware Train & Test Selection & PSNR$\uparrow$ & SSIM$\uparrow$ & LPIPS$\downarrow$ & \# Gaussians$\downarrow$ \\
            \midrule
            $\times$     & $\times$     & \textbf{23.13} & \textbf{0.716} & \textbf{0.153} & 803K \\
            $\times$     & $\checkmark$ & 22.36 & 0.699 & 0.176 & 590K \\
            $\checkmark$ & $\times$     & 22.18 & 0.676 & 0.195 & 803K \\
            \midrule
            \textbf{$\checkmark$ (Ours)} & \textbf{$\checkmark$} & 22.29 & 0.693 & 0.180 & \textbf{142K} \\
            \bottomrule
        \end{tabular}%
    }
\end{table}

\noindent\textbf{Ablation on Gaussian selection.}
\cref{tab:ab} evaluates the two components on N3DV~\cite{li2022neural}. Applying selection only at test time to a model trained without it reduces the Gaussian count by $26.5\%$ ($803$K to $590$K). With selection-aware training, the same selection removes $82.3\%$ ($803$K to $142$K) at comparable visual quality. In contrast, enabling selection during training without test-time pruning degrades PSNR to $22.18$,dB, as Gaussians trained to complement one another across chunks overlap when rendered all together. Compared with the dense baseline, our full model trades a $0.84$,dB drop in PSNR for an $82.3\%$ reduction in Gaussians.

\noindent\textbf{Analysis of Gaussian reuse across chunks.} To understand why selection-aware training enables compactness, we measure how long Gaussians remain active after their birth chunk (\cref{fig:lifespan_ablation}). Without selection during training, each chunk has enough capacity to reconstruct its own views independently, leaving little incentive for Gaussians to persist across chunks. When selection suppresses redundant generation in later chunks, earlier Gaussians are forced to extend their lifespans to cover the remaining regions. As a result, static background Gaussians initialized in the reference chunk stay active throughout the sequence and are reused by subsequent chunks, cutting the total Gaussian count by $74.3\%$ ($31.5$\,M to $8.1$\,M) on ExoRecon~\cite{grauman2024ego}.

\section{Conclusion}
\label{sec:conclusion}
We presented a pose-free, feed-forward framework for unified and compact 4D Gaussian reconstruction from unposed multi-view videos. Our autoregressive scheme processes sequences in temporal chunks while sharing camera parameters and propagating context through a bounded key--value cache, placing all Gaussians in a common coordinate frame without post-hoc alignment.  Error-guided Gaussian selection reuses previously reconstructed Gaussians and retains new ones only where the existing representation fails to explain the observations, reducing temporal redundancy. Compared with NoPo4D, our method improves PSNR on N3DV and ExoRecon with 95.2\% and 93.2\% fewer Gaussians, respectively, while reducing temporal warping error at chunk boundaries.

\noindent\textbf{Limitations and future work.}
Our framework assumes static cameras, which holds for many multi-view capture
settings but excludes handheld or moving rigs; extending the shared camera
parameters to time-varying poses is an interesting direction. In addition,
the accumulated Gaussian set grows as new content appears over time.
Retiring Gaussians whose temporal opacity has expired would further bound
memory for streaming over longer sequences.
{
    \small
    \bibliographystyle{ieeenat_fullname}
    \bibliography{main}
}

\clearpage
\appendix

\setcounter{table}{0}
\setcounter{figure}{0}
\setcounter{equation}{0}

\renewcommand{\thetable}{S\arabic{table}}
\renewcommand{\thefigure}{S\arabic{figure}}
\renewcommand{\theequation}{S\arabic{equation}}

\renewcommand*{\theHtable}{supp.\arabic{table}}
\renewcommand*{\theHfigure}{supp.\arabic{figure}}
\renewcommand*{\theHequation}{supp.\arabic{equation}}

\crefformat{table}{Table~#2#1#3}
\Crefformat{table}{Table~#2#1#3}
\crefformat{figure}{Fig.~#2#1#3}
\Crefformat{figure}{Figure~#2#1#3}

\clearpage
\maketitlesupplementary
\raggedbottom

\setcounter{section}{0}

\renewcommand*{\theHsection}{supp.\arabic{section}}

\renewcommand{\theequation}{S\arabic{equation}}
\setcounter{equation}{0}

\section{Method Details}
\label{sec:supp_method}
\subsection{Per-Chunk Gaussian Prediction}
\label{sec:supp_per_chunk}

\paragraph{Temporal visibility.}
As described in \cref{sec:per_chunk}, the temporal radii $r_g^{\pm}$ control how long each Gaussian remains visible before and after its source timestamp. Following 4DGT~\cite{xu20254dgt} and NoPo4D~\cite{balice2026no}, we set the scaling constant to $\kappa = 1/\sqrt{-2\ln 0.05} \approx 0.409$, so that the opacity falls to $5\%$ of its peak at the radius:
\begin{equation}
\exp\!\left(-\frac{(r_g^{\pm})^2}{2(\kappa r_g^{\pm})^2}\right) = 0.05 .
\end{equation}
Each radius thus directly represents the temporal extent of visibility in one direction. Unlike these methods, which use a single symmetric lifespan, we apply the same scale separately to the backward and forward radii. The same $\kappa$ is used during both training and inference.

\subsection{Autoregressive Cross-Chunk Reconstruction}
\label{sec:supp_ar}

\paragraph{KV cache layers.}
\label{sec:supp_kvcache}
In \cref{sec:ar_reconstruction}, we apply cross-chunk KV caching to 12 global attention blocks. In the geometry branch, DA3-Large~\cite{lin2025depth} alternates between frame-wise and global attention, and we cache the keys and values of its eight global attention blocks (the 10th, 12th, \dots, 24th of 24 blocks). The appearance branch adopts a Multi-View Pyramid Transformer (MVP)~\cite{kang2026multi}-style architecture, and we cache the four PRoPE global attention blocks in its third, coarsest stage (the 2nd, 4th, 6th, and 8th blocks of the stage). These blocks follow the reference--previous policy in \cref{eq:cached_attention}. The motion branch does not use cached context, and its blocks attend only to the tokens of the current chunk.
\subsection{Error-Guided Gaussian Selection}
\label{sec:supp_selection}

\subsubsection{Error Definitions}
\label{sec:supp_error}
We detail the criterion $u(p;\mathcal{S},t,v)$ used in \cref{sec:selection}. After warping a set of Gaussians $\mathcal{S}$ to time $t$ and rendering it from camera $v$, we obtain the color image $\hat{I}_t^v = \mathcal{R}(\mathcal{S}, t, v)$, the inverse depth map $\hat{D}_t^v$ given by the reciprocal of the rendered expected depth, and the accumulated opacity map $A_t^v$. We measure color and structural errors against the input image $I_t^v$, and depth error against the inverse depth $D_t^v$ predicted by the geometry branch.

At pixel $p$, the color error is
\begin{equation}
E_{\mathrm{rgb}}(p) = \tfrac{1}{3}\bigl\lVert \hat{I}_t^v(p) - I_t^v(p) \bigr\rVert_1 .
\end{equation}
For pixels with $A_t^v(p)>\delta$, we compute the inverse-depth error normalized by the median predicted inverse depth of the view:
\begin{equation}
E_{\mathrm{d}}(p) = \frac{\bigl| \hat{D}_t^v(p) - D_t^v(p) \bigr|}{\operatorname{median}(D_t^v)},
\end{equation}
and set $E_{\mathrm{d}}(p)=0$ elsewhere. The structural error $E_{\mathrm{s}}(p)$ is the local DSSIM~\cite{ssim}, $(1-\mathrm{SSIM})/2$, averaged over color channels. A pixel $p$ is underrepresented by $\mathcal{S}$ if any error exceeds its threshold:
\begin{equation}
u(p;\mathcal{S},t,v)=\mathbf{1}\bigl[
E_{\mathrm{rgb}}(p)>\epsilon_{\mathrm{rgb}}
\lor E_{\mathrm{d}}(p)>\epsilon_{\mathrm{d}}
\lor E_{\mathrm{s}}(p)>\epsilon_{\mathrm{s}}
\bigr],
\end{equation}
where $\mathbf{1}[\cdot]$ denotes the indicator function. The thresholds and window size are given in \cref{sec:impl}.

\subsubsection{Selection Algorithm}
\label{sec:supp_algorithm}
\cref{alg:selection} summarizes the error-guided selection procedure described in \cref{sec:selection}, including intra-chunk selection (Stages 1 and 2) and inter-chunk selection. $\textsc{Select}(\mathcal{C}, \mathcal{S})$ returns the Gaussians in $\mathcal{C}$ whose source pixels are underrepresented by $\mathcal{S}$ (\cref{sec:supp_error}). Before selection, we exclude candidates with base opacity below $0.01$ for efficiency, as they contribute negligibly to rendering. We additionally adjust the lifespans of earlier Gaussians during inter-chunk selection.

\paragraph{Boundary handling.}
The boundary timestamp $t_{k,1}$ is the overlap frame shared with chunk $k{-}1$, where both chunks generate Gaussians. Gaussians from the last frame of chunk $k{-}1$ are visible only up to this timestamp, while those in $\mathcal{G}_{k,1}$ cover the subsequent interval. Since selection determines whether the scene remains represented afterward, we apply two rules at this timestamp to stay consistent with the predicted lifespans.

First, when rendering coverage to decide which new Gaussians to add, we exclude the Gaussians from chunk $k{-}1$ whose source timestamp is $t_{k,1}$ and whose forward radius is zero. These Gaussians do not exist after the boundary; if included, they would appear to explain the boundary frame and could suppress the addition of Gaussians needed after the boundary. We keep them in the accumulated set, as they are still needed to render earlier timestamps.

Second, we select from all Gaussians in $\mathcal{G}_{k,1}$ rather than only those retained by intra-chunk selection. Intra-chunk selection judges Gaussians only against other Gaussians of chunk $k$, without considering the accumulated set, and may therefore remove content that the preceding chunks do not cover. Since the boundary frame is where chunk $k$ meets the accumulated set, we re-evaluate its Gaussians against the accumulated set to avoid losing content needed after the boundary.

\begin{algorithm}[t]
\footnotesize
\caption{Error-guided Gaussian selection}
\label{alg:selection}
\begin{algorithmic}[1]
\Require Gaussians $\mathcal{G}_{k,i}$ for chunks $k=1,\dots,K$ and timestamps $i=1,\dots,N$, after opacity pruning ($\alpha_g \geq 0.01$)
\Ensure Accumulated Gaussians $\mathcal{A}$
\Function{Select}{$\mathcal{C}, \mathcal{S}$}
    \State \Return $\{ g \in \mathcal{C} \mid u(p_g;\ \mathcal{S},\ \tau_g,\ v_g) = 1 \}$
\EndFunction
\Function{Accumulate}{$\mathcal{S}, (\mathcal{C}_1,\dots,\mathcal{C}_m)$}
    \For{$j = 1$ \textbf{to} $m$}
        \State $\mathcal{S} \gets \mathcal{S} \cup \Call{Select}{\mathcal{C}_j,\ \mathcal{S}}$
    \EndFor
    \State \Return $\mathcal{S}$
\EndFunction
\Statex
\For{$k = 1$ \textbf{to} $K$}
    \State $\mathcal{G}_k \gets \bigcup_{i=1}^{N} \mathcal{G}_{k,i}$
    \Statex \hspace{\algorithmicindent}\textit{// Intra-chunk selection}
    \State $\mathcal{T}_k \gets \bigcup_{i=1}^{N} \Call{Select}{\mathcal{G}_{k,i},\ \mathcal{G}_k \setminus \mathcal{G}_{k,i}}$ \Comment{Stage 1}
    \State $\mathcal{G}_k^{\text{intra}} \gets \Call{Accumulate}{\mathcal{T}_k,\ (\mathcal{G}_{k,\pi_1},\dots,\mathcal{G}_{k,\pi_N})}$ \Comment{Stage 2, $\pi = (1, N, 2, N{-}1, \dots)$}
    \Statex \hspace{\algorithmicindent}\textit{// Inter-chunk selection}
    \If{$k = 1$}
        \State $\mathcal{A} \gets \mathcal{G}_1^{\text{intra}}$
    \Else
        \State $\mathcal{E}_k \gets \{ g \in \mathcal{A} \mid \tau_g = t_{k,1},\ r_g^{+} = 0 \}$ \Comment{expired at boundary}
        \State $\mathcal{A} \gets \mathcal{A} \cup \Call{Select}{\mathcal{G}_{k,1},\ \mathcal{A} \setminus \mathcal{E}_k}$ \Comment{boundary}
        \State $\mathcal{A} \gets \Call{Accumulate}{\mathcal{A},\ (\mathcal{G}_k^{\text{intra}} \cap \mathcal{G}_{k,2},\dots,\mathcal{G}_k^{\text{intra}} \cap \mathcal{G}_{k,N})}$
    \EndIf
\EndFor
\State \Return $\mathcal{A}$
\end{algorithmic}
\end{algorithm}

\paragraph{Lifespan Correction.}

Since forward lifespans are predicted without observing future chunks, some Gaussians may remain visible after their content disappears. During inter-chunk selection, we shorten such outdated lifespans.

At each input timestamp $t$, let $E(t)$ denote the RGB reconstruction error over the input views. For each visible Gaussian $g$ from an earlier chunk, we compute a removal score
$s_g = \alpha_g \partial E(t) / \partial \alpha_g$
with a single backward pass. For Gaussians with $s_g > 0.2$, we shorten their forward radii as
\begin{equation}
r_g^+ \leftarrow \min\!\left(
r_g^+,\;
\frac{t-\tau_g}{\kappa\sqrt{-2\ln 0.1}}
\right),
\end{equation}
limiting their temporal weight to $0.1$ at $t$ while preserving their contributions at earlier timestamps. We then re-render and perform error-guided selection as usual. This correction is applied only at evaluation time and does not affect training.

\section{Training Details}
\label{sec:supp_training}

\paragraph{Initialization.}
We initialize the geometry and motion branches from the pretrained NoPo4D~\cite{balice2026no} checkpoint, keeping the DA3-based~\cite{lin2025depth} geometry branch frozen during training. For the appearance branch, we initialize both the backbone and the Gaussian prediction head from pretrained weights of an MVP~\cite{kang2026multi}-style architecture.

\paragraph{Training objective.}
We expand the total objective in \cref{eq:total_loss} as
\begin{equation}
\begin{aligned}
\mathcal{L}
= \mathcal{L}_{\mathrm{render}}
&+ \lambda_{\mathrm{flow}}\mathcal{L}_{\mathrm{flow}}
+ \lambda_{\mathrm{stat}}\mathcal{L}_{\mathrm{stat}}
+ \lambda_{\mathrm{vel}}\mathcal{L}_{\mathrm{vel}} \\
&+ \lambda_{\mathrm{life}}\mathcal{L}_{\mathrm{life}}
+ \lambda_{\mathrm{opa}}\mathcal{L}_{\mathrm{opa}},
\end{aligned}
\label{eq:supp_total_loss}
\end{equation}
where $\mathcal{L}_{\mathrm{render}}$ is the dual rendering loss in \cref{eq:dual_render_loss}. We describe each term below and list all weights in \cref{tab:supp_loss_weights}.

\subsection{Photometric Loss}
\label{sec:supp_photo}
For a rendered target view $\hat{I}_t^v = \mathcal{R}(\mathcal{S}, t, v)$ and its ground-truth target image $I_t^v$, the photometric loss is
\begin{equation}
\begin{aligned}
\mathcal{L}_{\mathrm{photo}}(\mathcal{S})
&= \lambda_{\mathrm{mse}} \mathcal{L}_{\mathrm{mse}}(\mathcal{S}) \\
&\quad + \lambda_{\mathrm{lpips}} \mathcal{L}_{\mathrm{lpips}}(\mathcal{S})
+ \lambda_{\mathrm{ssim}} \bigl(1 - \mathrm{SSIM}(\mathcal{S})\bigr),
\end{aligned}
\label{eq:supp_photo_loss}
\end{equation}
which is applied to both the accumulated and full Gaussian sets in \cref{eq:dual_render_loss}.

\subsection{Motion Regularization}
\label{sec:supp_motion}
Since positions are extrapolated linearly, small velocity errors grow with temporal distance and cause static content to drift. We therefore constrain the predicted motion with three terms.
\paragraph{Flow supervision.}
We supervise the motion branch with optical flow between adjacent context frames of the same camera within a chunk, in both directions. For each training sample, we use up to $8$ directed frame pairs. Let $F_{\mathrm{pred}}(p)$ denote the image-plane displacement predicted by the motion branch at pixel $p$, and $F_{\mathrm{gt}}(p)$ the corresponding SEA-RAFT~\cite{wang2024sea} flow. We set flows below $1$\,px to zero and clamp each flow component to $[-150, 150]$\,px. We define a visibility mask $M_{\mathrm{vis}}$ by a forward--backward consistency check with a cycle error of at most $30$\,px. The flow loss is
\begin{equation}
\mathcal{L}_{\mathrm{flow}} = \mathbb{E}_{p}\Bigl[\, w(p) \sum_{c \in \{x, y\}} \mathrm{SmoothL1}_{\beta}\bigl(F^{c}_{\mathrm{pred}}(p), F^{c}_{\mathrm{gt}}(p)\bigr) \Bigr],
\end{equation}
averaged over pixels and frame pairs, where $w(p)=3$ for visible moving pixels ($p \in M_{\mathrm{vis}}$ and $\lVert F_{\mathrm{gt}}(p)\rVert > 2$\,px) and $w(p)=1$ otherwise. Unlike the flow supervision of NoPo4D~\cite{balice2026no}, which is applied only to moving pixels, we apply the loss to all pixels so that static regions are also constrained.

\paragraph{Static regions.}
Since 2D flow does not constrain motion along the camera ray, we additionally suppress both the image-plane displacement and the relative depth change $\Delta Z/Z$ at static pixels. Let $M_{\mathrm{stat}}$ denote visible pixels with $\lVert F_{\mathrm{gt}}(p)\rVert < 1$\,px. For each frame pair,
\begin{equation}
\begin{aligned}
\mathcal{L}_{\mathrm{stat}}
&= \mathbb{E}_{p \in M_{\mathrm{stat}}}\bigl[\lVert F_{\mathrm{pred}}(p)\rVert_2\bigr] \\
&\quad + \mu\, \mathbb{E}_{p \in M_{\mathrm{stat}}}\bigl[\,|\Delta Z(p) / Z(p)|\,\bigr],
\end{aligned}
\end{equation}
where $\mu$ balances the two terms. We then average over the pairs that contain static pixels.

\paragraph{Velocity sparsity.}
We encourage most Gaussians to remain static by penalizing the mean velocity magnitude of all Gaussians before selection, across all chunks in a training sample:
\begin{equation}
\mathcal{L}_{\mathrm{vel}} = \mathbb{E}_{g}\Bigl[\tfrac{1}{2}\bigl(\lVert l_g^{+}\rVert_2 + \lVert l_g^{-}\rVert_2\bigr)\Bigr].
\end{equation}
The velocities are expressed per unit of global time by dividing each chunk-local velocity by the duration of its chunk in global timestamp units, so that the prior does not depend on the chunk length.

\subsection{Lifespan Regularization}
\label{sec:supp_life}
Inaccurate temporal radii either leave outdated content visible or remove Gaussians that should be reused. Recall that $r_g^{\pm}$ is the radius at which the temporal weight falls to $5\%$ (\cref{sec:supp_per_chunk}). Let $z = \ln(r_g^{\pm}/d^{\pm})$, where $d^{\pm}$ is the interval to the adjacent input frame in the corresponding direction. We penalize $z$ only outside a prescribed range $[\ln r_{\min}, \ln r_{\max}]$, with $r_{\min}$ and $r_{\max}$ in units of $d^{\pm}$:
\begin{equation}
\mathcal{L}_{\mathrm{life}}
= \mathbb{E}\bigl[
\max(0,\, z - \ln r_{\max})^2 + \max(0,\, \ln r_{\min} - z)^2
\bigr].
\label{eq:supp_lifespan_barrier}
\end{equation}
The expectation is taken over the radii of Gaussians predicted before selection, in directions that have an adjacent input frame. Inside the range, radii are unconstrained, so short-lived dynamic Gaussians and long-lived static ones can coexist. In the forward pass, we additionally clamp the radius to $[r_{\min} d^{\pm},\, r_{\max} d^{\pm}]$ using a straight-through estimator, so that the gradient with respect to $z$ is not attenuated even outside the range.

\subsection{Opacity Regularization}
\label{sec:supp_opa}
To discourage semi-transparent Gaussians that blend redundant content, we push the base opacities of the selected Gaussians toward $0$ or $1$:
\begin{equation}
\mathcal{L}_{\mathrm{opa}} = \mathbb{E}_{g \in \mathcal{G}^{\mathrm{accum}}_{K}}\Bigl[\exp\!\Bigl(-\frac{(\alpha_g - 0.5)^2}{0.05}\Bigr)\Bigr],
\end{equation}
where $\mathcal{G}^{\mathrm{accum}}_{K}$ is the accumulated set after the last chunk $K$ of a training sample, \ie, all Gaussians selected in the sample.

\subsection{Loss Weights}
\label{sec:supp_weights}
\cref{tab:supp_loss_weights} lists all loss weights and related hyperparameters.

\begin{table}[t]
\centering
\footnotesize
\caption{Loss weights and hyperparameters.}
\label{tab:supp_loss_weights}
\begin{tabular}{@{}llc@{}}
\toprule
Term & Parameter & Value \\
\midrule
Photometric & $\lambda_{\mathrm{mse}}$, $\lambda_{\mathrm{lpips}}$, $\lambda_{\mathrm{ssim}}$ & $1$, $0.5$, $0.05$ \\
Dual rendering & $\lambda_{\mathrm{full}}$ & $0.1$ \\
\midrule
Flow & $\lambda_{\mathrm{flow}}$ & $0.1$ \\
 & SmoothL1 threshold $\beta$ & $5$\,px \\
 & Moving-pixel threshold / weight & $2$\,px / $3$ \\
 & Visibility cycle-error threshold & $30$\,px \\
 & Per-component flow clamp & $150$\,px \\
 & Directed frame pairs per sample & $\leq 8$ \\
Static & $\lambda_{\mathrm{stat}}$, $\mu$ & $0.05$, $0.2$ \\
 & Static-pixel threshold & $1$\,px \\
Velocity & $\lambda_{\mathrm{vel}}$ & $0.01$ \\
\midrule
Lifespan & $\lambda_{\mathrm{life}}$ & $0.01$ \\
 & $[r_{\min}, r_{\max}]$ (units of $d^{\pm}$) & $[0.25, 300]$ \\
Opacity & $\lambda_{\mathrm{opa}}$ & $0.001$ \\
\bottomrule
\end{tabular}
\end{table}
\section{Evaluation Details}
\label{sec:supp_eval}

\subsection{Baseline Configurations}
\label{sec:supp_baselines}

\paragraph{Common input protocol.}
All methods receive the same temporal window per chunk: four timestamps $s, s{+}2, s{+}4, s{+}6$ at $448\times448$ resolution, with consecutive chunks starting every six frames ($s = 0, 6, \dots, 288$), giving 49 chunks per scene. Input frames are resized so that the short side is 448\,px (area interpolation) and center-cropped to $448\times448$, and intrinsics are adjusted accordingly; the same transform is applied to the ground-truth images.

\paragraph{Camera assignment.}
On N3DV, we use \texttt{cam05}, \texttt{cam10}, \texttt{cam15}, and \texttt{cam20} as inputs and hold out \texttt{cam00} for evaluation. For \textit{coffee\_martini}, where \texttt{cam15} is missing, \texttt{cam16} replaces it for all methods. On ExoRecon, the four exocentric cameras are used as input. The monocular-sequence baselines receive one image per timestamp, with the viewpoint cycling through the four input cameras over the four timestamps of a chunk. %
NoPo4D and our method receive all four cameras at every timestamp ($4\times4=16$ images per chunk).

\paragraph{4DGT~\cite{xu20254dgt}.}
We use the released checkpoint %
and provide the calibrated poses of the input images, as 4DGT requires posed input. Each chunk is reconstructed independently and rendered from its own Gaussians.

\paragraph{DGGT~\cite{chen2026dggt} and NeoVerse~\cite{yang2026neoverse}.} %
We use the released checkpoints. %
Both estimate camera poses from the input images, and each chunk is reconstructed and rendered independently in its own predicted coordinate frame. Both predict one Gaussian per input pixel, \ie, $4 \times 448^2 \approx 803\text{K}$ Gaussians per chunk.

\paragraph{NoPo4D~\cite{balice2026no}.}
Unless stated otherwise, each NoPo4D chunk is reconstructed and rendered independently, with shared boundary frames rendered from the later chunk. For the unified variant (Table~2, Table~3), every chunk's predicted input rig is aligned to the predicted rig of the first chunk with a positive-scale $\mathrm{Sim}(3)$ transform estimated from camera centers and orientations, without ground-truth cameras. Positions, rotations, scales, linear velocities, and color SH are transformed accordingly, and each Gaussian retains its own chunk-local time origin and span. All chunks then participate in every rasterization under their native temporal opacity decay.

\paragraph{Ours.}
We use a single model for all experiments, trained with selection-aware autoregressive training and without opacity SH. The first chunk serves as the reference chunk, its predicted per-camera rig is used for all subsequent chunks, and the KV cache follows the reference--previous policy. All selected Gaussians of the 49 chunks are merged into one representation, and every frame is rendered from this merged set.

\subsection{Pose Alignment}
\label{sec:supp_pose_alignment}

\paragraph{N3DV.}
The held-out \texttt{cam00} is never seen by any model, so its pose must be expressed in each method's predicted coordinate frame. For each method, we fit a positive-scale $\mathrm{Sim}(3)$ transform $(s, \mathbf{R}, \mathbf{t})$ that maps the calibrated input-camera centers $\{\mathbf{c}_v\}$ to the predicted centers $\{\hat{\mathbf{c}}_v\}$ in closed form (Umeyama):
\begin{equation}
\min_{s>0,\ \mathbf{R}\in SO(3),\ \mathbf{t}} \ \sum_{v} \big\| s\mathbf{R}\mathbf{c}_v + \mathbf{t} - \hat{\mathbf{c}}_v \big\|_2^2,
\end{equation}
and apply it to the calibrated pose of \texttt{cam00}. Only the target camera is transformed; the predicted Gaussians are left unchanged. For our method, the $\mathrm{Sim}(3)$ transform is fitted once using the input rig predicted in the first chunk, which is shared by all chunks. For chunk-wise NoPo4D, a separate $\mathrm{Sim}(3)$ transform is fitted for each chunk to that chunk's predicted rig. Calibrated intrinsics are used for \texttt{cam00} in all cases.

\paragraph{Evaluation-time pose alignment (EPA).}
Small errors in the predicted rig translate into a misaligned target camera after the $\mathrm{Sim}(3)$ mapping. Following standard evaluation practice in recent pose-free feed-forward 3D/4D Gaussian Splatting methods~\cite{ye2025noposplat, huang2025spfsplat, yang2026neoverse, ye2026yonosplat}, we perform evaluation-time pose alignment (EPA) by freezing the reconstructed Gaussians and intrinsics and refining only the target camera pose photometrically to decouple rendering fidelity from minor coordinate misalignment. With the Gaussians and intrinsics frozen, we optimize a unit quaternion and a translation of the \texttt{cam00} pose to minimize the MSE between the rendering and the ground-truth \texttt{cam00} image at the first target timestamp, using Adam with a learning rate of $10^{-4}$ for 100 iterations. For our method, EPA is performed once per scene at frame~1, and the refined pose is used for all evaluation timestamps of the sequence. For chunk-wise NoPo4D, EPA is performed once per chunk at its first target timestamp ($s{+}1$), and the refined pose is reused for the remaining targets $s{+}3$ and $s{+}5$ of that chunk. The unified NoPo4D variant uses the EPA pose of its first chunk throughout.

\paragraph{ExoRecon.}
Since evaluation is performed at the input cameras, all methods render directly from their own predicted camera poses (calibrated poses for 4DGT~\cite{xu20254dgt}), without $\mathrm{Sim}(3)$ alignment or EPA. For our method, these are the poses predicted in the first chunk and fixed for the whole sequence.

\begin{figure*}[t!]
  \centering
  \includegraphics[width=\textwidth]{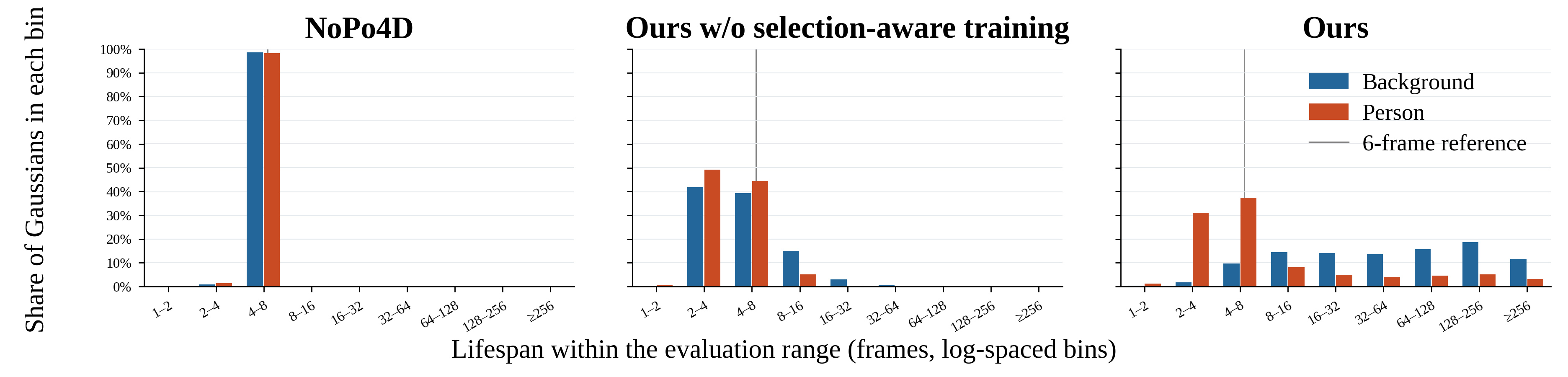}
  \caption{\textbf{Distributions of effective lifespans on ExoRecon}, averaged over scenes. Background and person Gaussians are normalized separately, and bins are log-spaced. The vertical line marks the 6-frame chunk span.}
  \label{fig:supp_lifespan_dist}
\end{figure*}

\subsection{Temporal Warping Error}
\label{sec:supp_warping_error}

We measure frame-to-frame stability with a motion-compensated RGB warping error on the held-out \texttt{cam00} of the six N3DV scenes, using all 295 frames (294 adjacent pairs) per scene. Optical flow is estimated only on ground-truth frames with SEA-RAFT~\cite{wang2024sea}, in both directions, without flow clipping or sub-pixel zeroing, so all methods share identical flow fields and masks. For a pair $(t, t{+}1)$, we warp the rendered frame $\hat{I}_t$ to $t{+}1$ by bilinear sampling with the backward flow $\mathbf{b}$, and exclude pixels that fall outside the image or fail the forward--backward consistency check:
\begin{equation}
\|\mathbf{b} + \mathcal{W}(\mathbf{f}, \mathbf{b})\|_2^2 \le 0.01\,\big(\|\mathbf{b}\|_2^2 + \|\mathcal{W}(\mathbf{f}, \mathbf{b})\|_2^2\big) + 0.5,
\end{equation}
where $\mathbf{f}$ is the forward flow and $\mathcal{W}(\mathbf{f}, \mathbf{b})$ denotes $\mathbf{f}$ warped by $\mathbf{b}$. The warping error of a pair is the mean $L_1$ RGB error (in $[0,1]$) over valid pixels,
\begin{equation}
E_{\text{warp}}(t) = \frac{1}{3|\Omega_t|} \sum_{p \in \Omega_t} \big\| \hat{I}_{t+1}(p) - \mathcal{W}(\hat{I}_t, \mathbf{b})(p) \big\|_1,
\end{equation}
which we average over pairs and then over scenes with equal weight; Table~\ref{tab:temporal-warp-breakdown} reports it multiplied by $10^3$. \textit{Moving} restricts $\Omega_t$ to pixels whose ground-truth flow magnitude is at least 1\,px. \textit{Boundary} averages the pairs whose second frame is the first frame of a new chunk ($t{+}1 = 6k$), \ie, the 48 chunk transitions. %
The same quantity computed on the ground-truth frames (GT reference) indicates the error floor due to flow inaccuracy, occlusions, and illumination changes. %
Since blur can also lower the warping error, it should be interpreted together with the per-frame image metrics.

\subsection{Gaussian Counting}
\label{sec:supp_gaussian_counting}

\begin{figure*}[t]
  \centering
  \includegraphics[width=\textwidth]{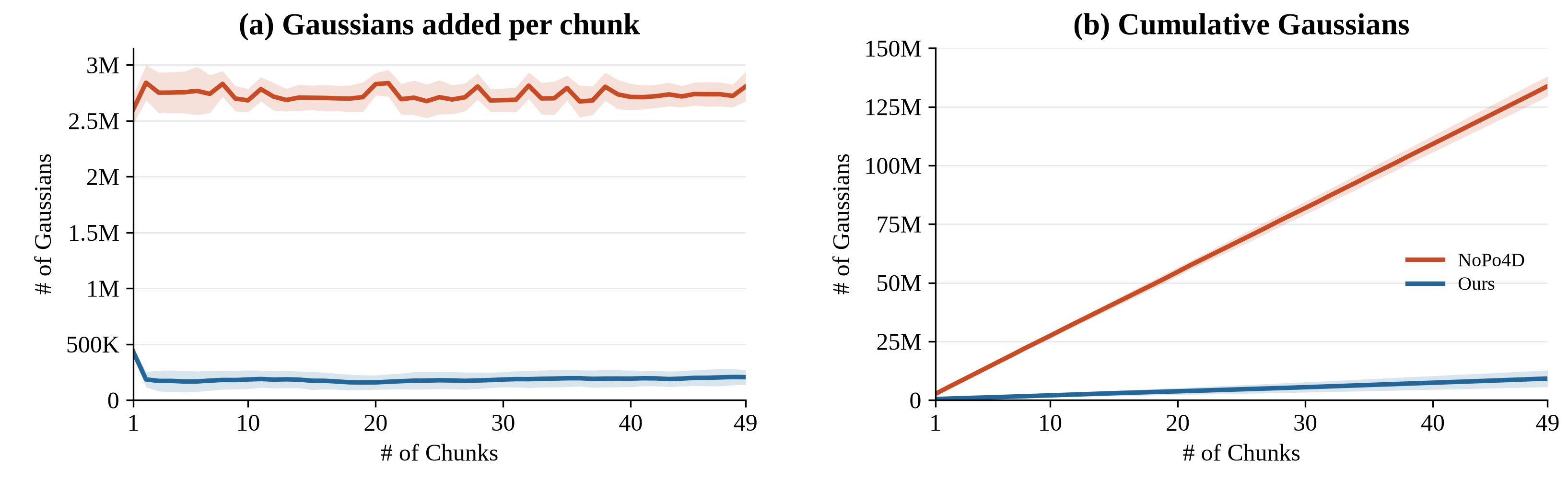}
  \caption{\textbf{Gaussian growth over the sequence on ExoRecon}, averaged over five scenes. (a) Number of Gaussians added in each chunk. (b) Cumulative number of Gaussians. We count Gaussians with opacity $\geq 0.01$. Shaded regions indicate the standard deviation across scenes.}
  \label{fig:supp_growth}
\end{figure*}

We report the number of Gaussians that each method needs to represent the evaluated sequence, divided by the number of chunks (49) to give the average per chunk in Table~1. For our method, this is the size of the final accumulated set $\mathcal{G}^{\text{accum}}_K$ after selection, which already excludes Gaussians with base opacity below $0.01$ (6.95M on average over N3DV scenes and 9.18M over ExoRecon scenes, \ie, 142K and 187K per chunk). Gaussians retained from earlier chunks are counted once, in the chunk in which they were selected. For the dense variants without test-time selection (Table~3), all predicted Gaussians are counted, $4\times4\times(448/2)^2 \approx 803\text{K}$ per chunk for our appearance branch. For NoPo4D, we count the Gaussians of each chunk after its native voxel fusion, and every chunk is counted separately since chunks are reconstructed independently. For the monocular baselines, we count all Gaussians predicted for a chunk. No opacity threshold is applied to the baselines. %
In \cref{fig:supp_growth} and the per-chunk analysis, we count only Gaussians with opacity $\ge 0.01$ for all methods.

\subsection{Evaluation Metrics}
\label{sec:supp_metrics}

We report PSNR on the full $448\times448$ image, SSIM (Gaussian window of size 11, data range 1), and LPIPS~\cite{zhang2018unreasonable} with an AlexNet backbone. %
Metrics are computed on floating-point renderings before any image or video encoding, averaged over images within a scene, and then over scenes with equal weight. All methods are evaluated on all 49 chunks of each scene, \ie, on the odd frames $1, 3, \dots, 293$ (147 novel timestamps per scene). On N3DV, these are rendered at the held-out \texttt{cam00} for every method (147 images per scene). On ExoRecon, the multi-view methods are evaluated at all four input cameras (588 images per scene), and the monocular-sequence baselines at one camera per timestamp as described in the main paper (147 images per scene). Ground-truth target frames never enter the encoder, the selection, or (apart from the single EPA frame on N3DV) any optimization.

\section{Additional Analysis}
\label{sec:supp_analysis}

\subsection{Temporal Consistency at Chunk Boundaries}
\label{sec:supp_boundary_consistency}

\begin{figure}[t]
  \centering
  \includegraphics[width=\linewidth]{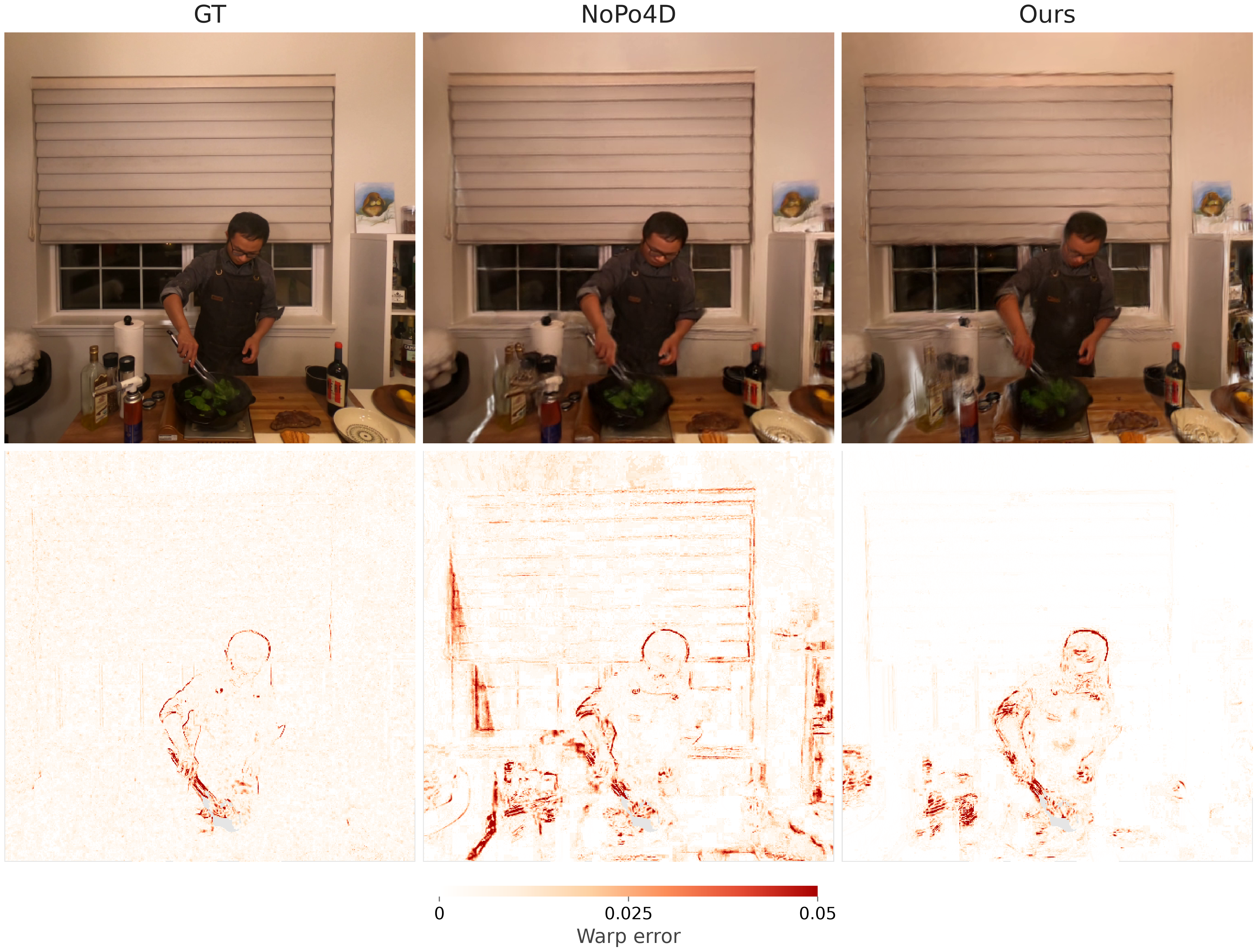}
  \caption{
    \textbf{Appearance and temporal warping error at a chunk boundary
    (\texttt{cook\_spinach}, frame $89\!\rightarrow\!90$).}
    Top: rendered RGB frames.
    Bottom: within-sequence motion-compensated warping error in $[0, 0.05]$
    (gray indicates occluded/out-of-frame pixels).
    While unified NoPo4D exhibits noticeable temporal flickering along
    static blinds and window frames, ours maintains stable backgrounds
    across chunk transitions.
  }
  \label{fig:temporal-warp-boundary}
\end{figure}

Autoregressive reconstruction mainly improves consistency at chunk boundaries. In Table~\ref{tab:temporal-warp-breakdown}, our method reduces the warping error ($\times 10^3$) at chunk boundaries to 3.91, compared with 7.01 for unified NoPo4D and 20.96 for chunk-wise NoPo4D. Fig.~\ref{fig:temporal-warp-boundary} visualizes this difference at a chunk boundary. Unified NoPo4D shows large errors on static structures such as the blinds and window frames, while our method maintains a stable background across the chunk transition. Our warping error can even fall below the GT reference: the GT frames contain small frame-to-frame sensor noise, whereas our static Gaussians render identically across frames.

\subsection{Analysis of Gaussian Reuse}
\label{sec:supp_reuse}
We next analyze how selection-aware training lets Gaussians be reused across chunks, extending the lifespan analysis in \cref{fig:teaser} and the survival analysis in \cref{fig:lifespan_ablation}. We report lifespan distributions and the growth of the number of Gaussians over the sequence, averaged over ExoRecon scenes.

\paragraph{Lifespan distributions.}
We analyze the effective lifespan of each Gaussian. The backward and forward radii are the temporal distances at which the temporal weight falls to $5\%$ of its peak, and we define the lifespan as their sum. For all methods, we obtain the effective lifespan by clipping this interval to the evaluation range (frames 0--294).

\begin{figure}[t]
  \centering
  \includegraphics[width=\linewidth]{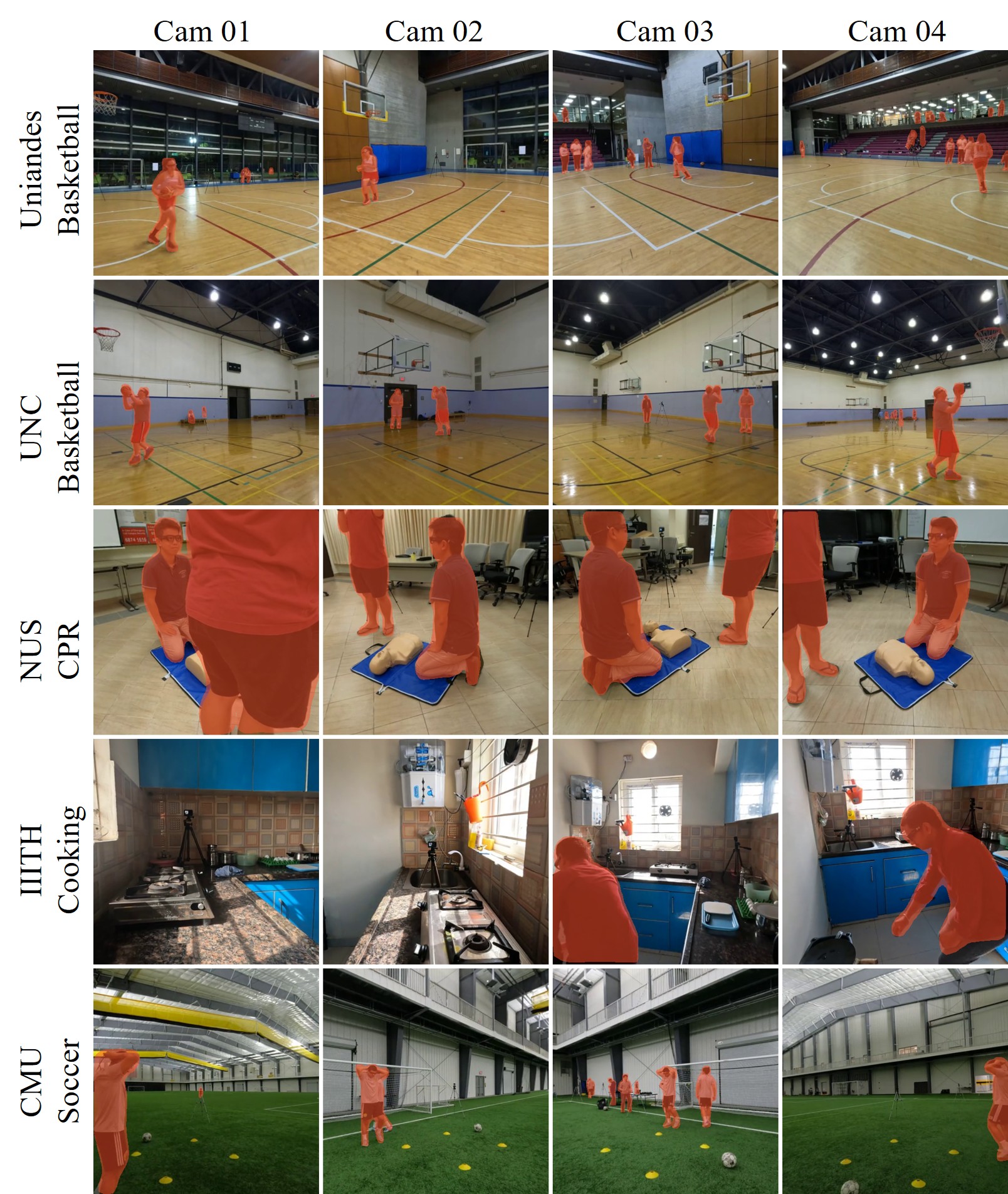}
  \caption{\textbf{Person masks on ExoRecon scenes.} We apply a COCO-pretrained Mask R-CNN with a ResNet-50 FPN backbone to the input images (2,960 images from 5 sequences, 4 cameras, and even frames 0--294). We keep person instances with detection scores above $0.35$, threshold pixel masks at $0.4$, merge them per image, and dilate the result with a $3\times3$ kernel. A Gaussian is classified as a person Gaussian if, in at least one camera, it falls inside the mask and its depth is within $1.15\times$ that of the frontmost Gaussian at that pixel.}
  \label{fig:supp_object_mask}
\end{figure}

To separate static and dynamic content, we classify Gaussians as background or person. We obtain person masks by applying a COCO-pretrained Mask R-CNN~\cite{he2017mask} to the input RGB images (\cref{fig:supp_object_mask}). These masks are used only for this analysis and are not given to the model. We project each Gaussian into the four cameras of its nearest input frame and classify it as a person Gaussian if, in at least one camera, it falls inside the mask and lies close to the frontmost Gaussian at that pixel.

\cref{fig:supp_lifespan_dist} shows the resulting distributions averaged over ExoRecon scenes. NoPo4D predicts nearly identical distributions for background and person Gaussians, with almost all lifespans concentrated around the 6-frame chunk span. Since each chunk is reconstructed and supervised independently, even static content must be regenerated in every chunk. Without selection-aware training, our model begins to assign slightly longer lifespans to the background, but most Gaussians still expire within one or two chunks. With selection-aware training, the model learns to set lifespans from scene content: background Gaussians are reused in later chunks, and only dynamic regions are refreshed. The representation becomes much more compact, at a moderate cost in reconstruction quality (\cref{tab:ab}).

\paragraph{Gaussians added per chunk.}
\cref{fig:supp_growth} shows the number of Gaussians added in each chunk and the cumulative total, averaged over ExoRecon scenes. NoPo4D generates about 2.73M new Gaussians in every chunk, so its total grows linearly and reaches 133.8M after 49 chunks. Our method adds 432K Gaussians in the first chunk, but from the second chunk onward, background Gaussians from earlier chunks are reused and the number of added Gaussians drops to 182K per chunk on average. The remaining additions mainly correspond to short-lived dynamic regions that are refreshed in each chunk. As a result, our method adds $15.0\times$ fewer Gaussians per chunk than NoPo4D after the first chunk, and its cumulative total reaches 9.18M, $14.6\times$ smaller than that of NoPo4D.

\subsection{Comparison with Simple Pruning}
\label{sec:supp_pruning}
We compare error-guided selection with simple pruning strategies that retain the same number of Gaussians (\cref{tab:supp_pruning}). All methods start from the same dense prediction of our selection-aware model, and only the criterion for choosing which Gaussians to keep differs. Error-guided selection outperforms random subsampling and opacity-based pruning on N3DV dataset. Compared with the dense prediction, it reduces the number of Gaussians by $82.3\%$ while achieving better PSNR, SSIM, and LPIPS. Opacity-based pruning performs worst, as it keeps highly opaque but redundant Gaussians that represent the same content while discarding those needed for regions that other Gaussians do not cover.

\begin{table}[t]
\centering
\footnotesize
\caption{\textbf{Comparison with simple pruning on N3DV.} All methods start from the same dense prediction, retain the same number of Gaussians per chunk, and are rendered with the same cameras. Our result matches \cref{tab:main_quantitative}. Best and second-best results are shown in bold and underlined, respectively.}
\label{tab:supp_pruning}
\setlength{\tabcolsep}{3pt}
\begin{tabular}{@{}lcccc@{}}
\toprule
Method & \# GS$\downarrow$ & PSNR$\uparrow$ & SSIM$\uparrow$ & LPIPS$\downarrow$ \\
\midrule
Dense (reference) & 803K & \underline{22.18} & \underline{0.676} & \underline{0.195} \\
\midrule
Random subsampling & 142K & 18.95 & 0.663 & 0.221 \\
Opacity-based pruning & 142K & 13.05 & 0.534 & 0.332 \\
Error-guided selection (Ours) & 142K & \textbf{22.29} & \textbf{0.693} & \textbf{0.180} \\
\bottomrule
\end{tabular}
\end{table}

\begin{table}[t]
\centering
\footnotesize
\caption{\textbf{Full-sequence storage and rendering efficiency on N3DV}, averaged over six scenes.
FPS is measured over 147 evaluation frames in playback order,
including 48 serial chunk transfers for the streaming settings.
Initial loading and reconstruction are excluded.
Both streaming settings run without prefetching.
For file streaming on Lustre, zero client page-cache residency is verified before each chunk read.
Peak GPU memory is the peak CUDA tensor memory allocated by PyTorch during playback.
Host memory is the measured increase in process RSS from preloading all chunks into CPU RAM.
All measurements use a single NVIDIA B200 at $448\times448$ resolution.}
\label{tab:supp_efficiency}
\setlength{\tabcolsep}{3pt}
\resizebox{\columnwidth}{!}{%
\begin{tabular}{@{}lcccc@{}}
\toprule
Method
& Storage
& Peak GPU mem.
& Host mem.
& FPS$\uparrow$ \\
& (GB)$\downarrow$
& (GB)$\downarrow$
& (GB)$\downarrow$
& \\
\midrule
NoPo4D~\cite{balice2026no} (unified)
& 21.63 & 25.15 & -- & 84.0 \\
NoPo4D~\cite{balice2026no} (CPU)
& 21.63 & \textbf{1.05} & 21.64 & 123.9 \\
NoPo4D~\cite{balice2026no} (disk)
& 21.63 & \textbf{1.05} & -- & 14.3 \\
\midrule
Ours (unified)
& \textbf{1.17} & 1.85 & -- & \textbf{182.0} \\
\bottomrule
\end{tabular}%
}
\end{table}

\subsection{Efficiency}
\label{sec:supp_efficiency}

\paragraph{Storage and rendering.}
\cref{tab:supp_efficiency} compares the cost of storing and rendering the full sequence on N3DV. All configurations store the Gaussian representation of the full sequence. We evaluate NoPo4D in three configurations. For unified rendering, we align all chunks to the camera rig of the first chunk using Sim(3) and keep the full sequence on the GPU. For chunk streaming, we keep only the chunk containing the query time on the GPU and load the next chunk from CPU memory or from disk. The two unified configurations use the same decoder and render Gaussians with effective opacity of at least $0.001$. We measure rendering speed by playing back the 147 evaluation frames in order, including the cost of switching chunks.

Our compact representation stores the full sequence in 1.17\,GB, $18.5\times$ smaller than NoPo4D. Under unified rendering, our method is $2.2\times$ faster (182.0 vs.\ 84.0 FPS) and uses $13.6\times$ less GPU memory (1.85 vs.\ 25.15\,GB). Chunk streaming reduces the peak GPU memory of NoPo4D to 1.05\,GB. Preloading all chunks into CPU memory increases host memory by 21.64\,GB and achieves 123.9 FPS, while streaming from disk achieves 14.3 FPS. Prefetching the next chunk only marginally improves CPU streaming and does not improve disk streaming, as loading a chunk from disk takes longer than rendering its frames. Our method achieves the highest mean playback FPS among the evaluated configurations.

\paragraph{Reconstruction time.}
These rendering benefits come at a one-time reconstruction cost. \cref{tab:supp_recon_time} reports the reconstruction time per input timestamp on N3DV. With the same input, our method takes 270\,ms per timestamp, compared with 117\,ms for NoPo4D. Gaussian prediction alone takes 152\,ms, only $1.3\times$ that of NoPo4D. The remaining 119\,ms is spent on error-guided selection, which reduces the number of Gaussians by $82\%$ (\cref{tab:ab}) and yields the storage, rendering, and memory benefits above. Since selection is performed once per sequence, the compact representation can then be stored, loaded, and rendered repeatedly at a lower cost.

\begin{table}[t]
\centering
\footnotesize
\caption{\textbf{Reconstruction time per input timestamp on N3DV}, averaged over six scenes. Each timestamp consists of four input views, and the time is obtained by dividing the reconstruction time of a full sequence by its 148 input timestamps. Time is measured from the input frames on the GPU to the final Gaussians, using a single NVIDIA B200.}
\label{tab:supp_recon_time}
\setlength{\tabcolsep}{4pt}
\begin{tabular}{@{}lccc@{}}
\toprule
Method & Prediction (ms) & Selection (ms) & Total (ms)$\downarrow$ \\
\midrule
NoPo4D~\cite{balice2026no} & 116.7 & -- & \textbf{116.7} \\
Ours   & 151.6 & 118.9 & 270.4 \\
\bottomrule
\end{tabular}
\end{table}

\begin{table}[t]
\centering
\footnotesize
\setlength{\tabcolsep}{4pt}
\caption{\textbf{Test-time optimization results.} All methods use ground-truth camera poses. Steps denote the total number of optimization steps for each scene; 4DGaussians uses 3K coarse and 14K fine steps, and NoPo4D uses 50 steps per chunk. The evaluation follows \cref{tab:main_quantitative}. Best and second-best results are shown in \textbf{bold} and \underline{underlined}, respectively.}
\label{tab:supp_tto}
\begin{tabular}{@{}llcccc@{}}
\toprule
Method & Type & Steps
& PSNR$\uparrow$
& SSIM$\uparrow$
& LPIPS$\downarrow$ \\
\midrule

\multicolumn{6}{c}{\textbf{ExoRecon (Novel Time)}} \\
\midrule
4DGaussians~\cite{wu20244d} & Per-scene & 17K
& 34.76 & 0.953 & 0.064 \\
Ex4DGS~\cite{lee2024fully} & Per-scene & 40K
& \underline{35.59} & \underline{0.965} & \underline{0.044} \\
NoPo4D~\cite{balice2026no} & TTO & 2.5K
& 28.28 & 0.944 & 0.059 \\
\midrule
Ours & TTO & 1K
& \textbf{35.70} & \textbf{0.973} & \textbf{0.024} \\

\midrule
\multicolumn{6}{c}{\textbf{N3DV (Novel Time \& Novel View)}} \\
\midrule
4DGaussians~\cite{wu20244d} & Per-scene & 17K
& \textbf{26.46} & \textbf{0.897} & \textbf{0.068} \\
Ex4DGS~\cite{lee2024fully} & Per-scene & 40K
& 24.92 & \underline{0.858} & \underline{0.102} \\
NoPo4D~\cite{balice2026no} & TTO & 2.5K
& 24.54 & 0.842 & 0.104 \\
\midrule
Ours & TTO & 1K
& \underline{26.02} & 0.834 & 0.120 \\
\bottomrule
\end{tabular}
\end{table}

\begin{table}[t]
\centering
\footnotesize
\caption{\textbf{Effect of opacity SH on N3DV.} N3DV evaluates novel timestamps at a held-out camera. ``Sel.'' indicates selection-aware training and test-time selection. NoPo4D with opacity SH uses the official checkpoint. Best and second-best results are shown in \textbf{bold} and \underline{underlined}, respectively.}
\label{tab:supp_opacity_sh}
\setlength{\tabcolsep}{4pt}
\begin{tabular}{@{}llcccc@{}}
\toprule
Method & Sel. & Opacity SH & PSNR$\uparrow$ & SSIM$\uparrow$ & LPIPS$\downarrow$ \\
\midrule
NoPo4D~\cite{balice2026no} & -- & $\times$ & 21.76 & 0.703 & 0.156 \\
NoPo4D~\cite{balice2026no} & -- & $\checkmark$ & 21.02 & 0.684 & \textbf{0.151} \\
\midrule
Ours & $\times$ & $\times$ & \textbf{23.13} & \textbf{0.716} & 0.153 \\
Ours & $\times$ & $\checkmark$ & \underline{22.78} & \underline{0.711} & \underline{0.152} \\
\midrule
Ours & $\checkmark$ & $\times$ & 22.29 & 0.693 & 0.180 \\
Ours & $\checkmark$ & $\checkmark$ & 20.21 & 0.673 & 0.194 \\
\bottomrule
\end{tabular}
\end{table}

\begin{table}[t]
\centering
\footnotesize
\caption{\textbf{Ablation on the KV cache policy} on N3DV, averaged over six scenes.
\# GS is the total number of Gaussians per scene after selection, and KV is the cache memory retained at the end of the sequence.
Best and second-best results are shown in \textbf{bold} and \underline{underlined}, respectively, determined before rounding.}
\label{tab:kv_ablation}
\setlength{\tabcolsep}{3.5pt}
\begin{tabular}{@{}l ccccc@{}}
\toprule
KV policy & PSNR$\uparrow$ & SSIM$\uparrow$ & LPIPS$\downarrow$ & \# GS$\downarrow$ & KV (GB)$\downarrow$ \\
\midrule
No KV          & 22.05 & 0.663 & 0.217 & 8.39M & \textbf{0} \\
Reference only & \underline{22.49} & 0.684 & 0.191 & 7.12M & \underline{1.22} \\
Previous only  & \textbf{22.52} & 0.691 & 0.187 & \underline{6.96M} & \underline{1.22} \\
Full history   & 22.12 & \textbf{0.693} & \textbf{0.175} & 6.97M & 59.79 \\
Ours           & 22.29 & \underline{0.693} & \underline{0.180} & \textbf{6.95M} & 2.44 \\
\bottomrule
\end{tabular}
\end{table}

\section{Additional Results}
\label{sec:supp_results}

\subsection{Test-Time Refinement}
\label{sec:supp_tto}
We further apply test-time refinement to our feed-forward reconstruction. Starting from the accumulated Gaussians, we refine them for 1K steps. \cref{tab:supp_tto} compares the results with per-scene optimization methods as well as test-time-refined NoPo4D. All methods, including the per-scene optimization baselines, are optimized only on the context frames of the input cameras, and the evaluation frames are not used for optimization. Since NoPo4D reconstructs each chunk independently and the full sequence contains too many Gaussians to optimize jointly, we refine each chunk separately for 50 steps, totaling approximately 2.5K steps per scene. In contrast, our compact representation allows the full sequence to be refined jointly in 1K steps. On ExoRecon, our method achieves the best results on all metrics. On N3DV, it ranks second in PSNR with only 1K steps, although its SSIM and LPIPS remain below those of the per-scene methods.

\subsection{Why Scalar Opacity?}
\label{sec:supp_opacity_sh}
In the main comparisons, both our method and NoPo4D use scalar opacity, since our goal is a unified representation that generalizes to novel views and reuses Gaussians across time.

Opacity SH lets opacity vary with viewing direction, but this does not help novel-view reconstruction. On N3DV, which evaluates a held-out viewpoint, opacity SH lowers PSNR and SSIM for both NoPo4D and our model without selection. The degradation becomes larger with selection, lowering PSNR by 2.08\,dB. This is likely because our selection decides which Gaussians to keep based on reconstruction errors at the input cameras, and with view-dependent opacity, these input-view errors become less representative of a Gaussian's contribution at the held-out viewpoint.

\subsection{KV Cache Policy Ablation}
\label{sec:supp_kv_ablation}

\cref{tab:kv_ablation} evaluates the contribution of cross-chunk KV caching to reconstruction quality, Gaussian compactness, and memory efficiency on N3DV. All configurations share the same camera parameters and Gaussian selection procedure, isolating the effect of cross-chunk feature propagation at inference time.

\paragraph{Effect of cross-chunk context.}
Without KV caching (\textit{No KV}), each chunk predicts Gaussians independently in the shared coordinate frame without cross-chunk feature constraints. Because earlier Gaussians are less aligned with newly predicted chunks, error-guided selection adds 20.7\% more Gaussians (8.39M vs.\ 6.95M), while reconstruction quality degrades across all metrics: PSNR drops from 22.29 to 22.05\,dB, SSIM from 0.693 to 0.663, and LPIPS worsens from 0.180 to 0.217. Cross-chunk context therefore helps both quality and compactness.

\paragraph{Choice of cached chunks.}
We further examine which temporal context should be retained. Both single-chunk policies improve over \textit{No KV} with only 1.22\,GB of cache memory. Between the two, \textit{Previous only} outperforms \textit{Reference only} across all reconstruction metrics and Gaussian count (PSNR: 22.52 vs.\ 22.49\,dB; SSIM: 0.691 vs.\ 0.684; LPIPS: 0.187 vs.\ 0.191; \#\,GS: 6.96M vs.\ 7.12M), so the preceding chunk is the more useful of the two. Adding the reference chunk (\textit{Ours}) lowers PSNR slightly (22.29 vs.\ 22.52\,dB) but improves LPIPS (0.180 vs.\ 0.187), with comparable SSIM (0.693 vs.\ 0.691) and Gaussian count (6.95M vs.\ 6.96M).

\paragraph{Bounded memory versus full history.}
Retaining the entire history (\textit{Full history}) increases cache memory by $24.5\times$ to 59.79\,GB and scales linearly with sequence length. While it yields a slightly lower LPIPS (0.175 vs.\ 0.180), it achieves comparable SSIM (0.693), lower PSNR (22.12 vs.\ 22.29\,dB), and requires slightly more Gaussians (6.97M vs.\ 6.95M). Keeping only the reference and previous chunks thus performs comparably to full history with 24.5× less cache memory, which no longer grows with sequence length.

\end{document}